\documentclass[10pt,a4paper]{article}
\usepackage{icwm-style}
\usepackage{fontawesome5}
\usepackage{tikz}
\usetikzlibrary{arrows.meta,positioning}
\usepackage{algorithm,algpseudocode}
\definecolor{Teal}{HTML}{126B71}
\usepackage{amsfonts}
\usepackage{fancyvrb}
\usepackage{array}
\usetikzlibrary{calc,shapes.geometric,backgrounds}
\definecolor{Ochre}{HTML}{A45A16}
\definecolor{Navy}{HTML}{22252A}
\definecolor{Rule}{HTML}{C1C6C9}
\definecolor{Mist}{HTML}{F1F2F3}

\newcommand{\hi}[1]{\textcolor{Teal}{\textbf{#1}}}

\newcommand{\ci}[2]{\ensuremath{[#1,\,#2]}}
\newcommand{\researchq}[2]{\subsection{#2}\label{rq:#1}}
\newcommand{\thd}[1]{\textsf{\bfseries\color{Navy}#1}}
\newcommand{\smalltab}{\small\setlength{\tabcolsep}{3pt}\renewcommand{\arraystretch}{1.0}}
\newcommand{\wideplot}[3]{\begin{figure*}[t]\centering #1\par\caption{#2}\label{#3}\end{figure*}}
\tikzset{viz/.style={x=1mm,y=1mm,every node/.style={font=\sffamily\footnotesize,inner sep=0pt,text=Navy},line cap=round,line join=round},
  flow/.style={-{Stealth[length=1.7mm,width=1.4mm]},line width=.75pt,draw=Slate},
  head/.style={anchor=west,font=\sffamily\bfseries\scriptsize},
  item/.style={anchor=west,align=left},
  tick/.style={font=\scriptsize\sffamily,text=Slate},
  pts/.style={anchor=east,font=\bfseries\sffamily\footnotesize}}

\tikzset{capR/.style={font=\sffamily\bfseries\footnotesize,anchor=west},
 rtxt/.style={font=\sffamily\scriptsize,align=center},
 rb/.style={rounded corners=2pt,fill=white,draw=Rule,minimum height=7mm,inner xsep=2mm,font=\sffamily\footnotesize},
 edgeR/.style={-{Stealth[length=1.75mm,width=1.45mm]},line width=.85pt},
 rc/.style={font=\sffamily\bfseries\scriptsize,align=center}}
\colorlet{Indigo}{Crimson}
\colorlet{Sea}{Teal}
\definecolor{Gold}{HTML}{986027}
\definecolor{Clay}{HTML}{772432}
\definecolor{Ivory}{HTML}{F8E9CC}
\definecolor{Iron}{HTML}{5F6A72}
\definecolor{Sand}{HTML}{DAD7CB}
\definecolor{River}{HTML}{3C969B}
\definecolor{Peach}{HTML}{ECAC82}
\newcommand{\coverArt}[3]{\begin{scope}[shift={(#1,#2)},scale=#3]
\fill[Ink!10] (.5,-10.4) ellipse(10 and 1.6);
\fill[Clay] (-8,-9)--(5,-11.2)--(8,-9.4)--(8,9.3)--(-5,11.5)--(-8,9.8)--cycle;
\fill[Ivory] (-7,9.8)--(-5.1,11.1)--(7.55,9.1)--(5,7.5)--cycle;
\fill[Sand] (5,-10.7)--(7.65,-9.2)--(7.65,9.1)--(5,7.5)--cycle;
\foreach \x in {5.4,6.2,7}{\draw[white!85!Sand,line width=.32pt] (\x,-10.45+.58*\x-3)--++(0,18);}
\fill[Teal] (5,-7)--(6.8,-6)--(6.8,-12.7)--(5.9,-11.6)--(5,-12.7)--cycle;
\begin{scope}[cm={1,-.155,0,1,(-8,9.8)}]
\fill[Crimson,rounded corners=.45mm] (0,0) rectangle (13.5,-19.2);
\fill[Clay] (0,-.3) rectangle (1.6,-19);
\draw[white,opacity=.32,line width=.45pt] (1.85,-.4)--(1.85,-18.9);
\draw[Ivory!76!Crimson,line width=.35pt] (2.55,-.95) rectangle (12.65,-18.2);
\foreach \y in {-2,-2.6,-16.7,-17.3}{\draw[Ivory,line width=.5pt] (.18,\y)--(1.45,\y);}
\fill[Ivory] (7.6,-7.2) circle(3.7);\fill[Crimson!64!Ivory] (8.8,-6.3) circle(1.25);
\fill[Clay] (3.9,-9.5)--(5.4,-8.9)--(9.1,-8.8)--(11.4,-9.5)--cycle;
\fill[Clay] (6.15,-9.4)--(6.83,-5.9)--(7.7,-5.9)--(8.25,-9.4)--cycle;
\fill[Clay] (6.22,-5.22)--(7.26,-4.35)--(8.35,-5.22)--cycle;
\draw[Clay,line width=.5pt] (6.67,-5.22)--(6.67,-5.94)--(7.94,-5.94)--(7.94,-5.22);
\foreach \y in {-10,-11.05,-12.1}{\draw[Ivory,line width=.44pt] (3.6,\y) .. controls (5.2,\y+.95) and (6.5,\y-.85) .. (8,\y) .. controls (9.4,\y+.8) and (10.5,\y-.6) .. (11.6,\y);}
\draw[Ivory,line width=1pt] (4,-14.5)--(11.2,-14.5);\draw[Ivory,line width=.5pt] (5.4,-15.9)--(9.8,-15.9);
\end{scope}\end{scope}}
\newcommand{\portraitArt}[3]{\begin{scope}[shift={(#1,#2)},scale=#3]
\fill[Ink!10] (.45,-.65) circle(10.1);\fill[white] (0,0) circle(10.2);
\begin{scope}\clip (0,0) circle(9.4);\fill[Sand!55] (-10,-10) rectangle (10,10);
\fill[Clay!34!Ink] (-5,-5)..controls(-6.9,-2.5)and(-6.4,3.9)..(-4,6.1)..controls(-.5,9.9)and(5.3,6.4)..(5.55,2.1)..controls(5.7,-2)and(7,-3)..(5.15,-5.4)--cycle;
\fill[Peach] (-1.75,-1.2)--(-1.8,-4.4)--(0,-7)--(2,-4.4)--(1.6,-.8)--cycle;
\fill[Gold!50!Peach] (-1.65,-1.6)--(-1.65,-3.85)..controls(-.7,-3.7)and(.9,-3.2)..(1.75,-1.8)--cycle;
\fill[Peach] (0,5.55)..controls(5.2,5.5)and(4.6,-1.85)..(.6,-2.75)..controls(-2,-3.3)and(-4.4,-.4)..(-4,3.1)--cycle;
\fill[Clay!34!Ink] (-4.7,1.1)..controls(-3,1.45)and(-1.2,3.15)..(-.8,4.8)..controls(.55,3.6)and(2.15,2.7)..(4.7,2.45)--(3.35,5.75)--(-1,7)--(-4.6,5.3)--cycle;
\foreach \a in {-1.35,2.15}{\fill[Ink] (\a,1.13) ellipse(.24 and .34);\draw[Clay!40!Ink,line width=.4pt] (\a-.8,1.92) to[bend left=18] (\a+.65,1.99);}
\draw[Clay,line width=.45pt] (-.52,-1.03) to[bend right=22] (1.48,-1.05);
\fill[white] (0,-5.1)--(-2.2,-3.8)--(-4.15,-6)--(0,-11)--(4,-6)--(2.1,-3.8)--cycle;
\foreach \d in {-1,1}{\begin{scope}[xscale=\d]
\fill[Teal] (0,-10)--(2.2,-3.95)..controls (6,-4.5) and (9,-6)..(9,-10)--cycle;
\fill[River] (2.2,-3.95)--(4.75,-5.1)--(3.05,-5.55)--(3.8,-6.75)--(0,-10)--cycle;
\fill[Ivory] (4.08,-.65) circle(.45);\end{scope}}
\end{scope}\draw[Teal,line width=.6pt] (0,0) circle(10.15);\end{scope}}
\newcommand{\cityArt}[3]{\begin{scope}[shift={(#1,#2)},scale=#3]
\begin{scope}\clip (0,0) circle(11.9);\fill[River!11] (-13,-13) rectangle (13,13);
\fill[orange!50!Ivory] (4.7,5.5) circle(3.7);
\fill[Teal!20] (-14,-3)--(-9,4)--(-6,2)--(-2,6.5)--(4,0)--(9,4.5)--(13,.5)--(13,-6)--cycle;
\foreach \x/\w/\y in {-12/3/1,-8/4/3,-5/3/5,-1/2/2,2/3/1,6/3/3,9/3/4}{\fill[River!70] (\x,-4) rectangle (\x+\w,\y);\fill[Teal!80] (\x,-4) rectangle (\x+.8,\y);}
\fill[Teal] (-5,-3) rectangle (-2,5);\fill[Clay] (-5.35,5)--(-3.5,8.35)--(-1.65,5)--cycle;\fill[Ivory] (-3.5,3.5) circle(.8);
\foreach \x in {-10,-7,-2,1,5,8}{\fill[white] (\x,-3) rectangle ++(3,3.4);\fill[Crimson] (\x-.45,.4)--(\x+1.5,2.2)--(\x+3.4,.4)--cycle;\foreach \z in {.6,1.8}{\fill[Iron] (\x+\z,-1.4) rectangle ++(.65,1.15);}}
\fill[River] (-13,-13) rectangle (13,-3);\fill[Teal] (-13,-3) rectangle (13,-2);
\foreach \x in {-12,-4,4}{\fill[Ink!68] (\x,-6)--(\x,-2.75)--(\x+8,-2.75)--(\x+8,-6)--(\x+7,-6) arc[start angle=0,end angle=180,x radius=3mm,y radius=2mm]--cycle;}
\foreach \x/\y in {-7/-6,-4/-8,1/-7,4/-8.5,-1/-10}{\draw[white,opacity=.8,line width=.5pt] (\x,\y)--++(3.5,0);}\end{scope}\end{scope}}
\newcommand{\campusArt}[3]{\begin{scope}[shift={(#1,#2)},scale=#3]
\fill[Sand!50] (0,0) circle(11.8);\fill[Ink!18] (.2,-7.6) ellipse (10.8 and 1.4);
\fill[Iron] (-8,-6.5) rectangle (8,1.4);\fill[Clay] (-7,-6.5) rectangle (7,1.4);
\foreach \x in {-7,-4,-1,2,5}{\fill[Sand] (\x,-6.2) rectangle ++(1.95,7.4);\fill[white] (\x,-6.2) rectangle ++(1.25,7.4);\fill[Ivory] (\x-.2,.65) rectangle ++(2.4,.65);}
\fill[Iron] (-9.8,1.25)--(0,6.8)--(9.8,1.25)--cycle;\fill[white] (-9.8,1.75)--(0,7.3)--(9.8,1.75)--cycle;\fill[Crimson] (-7.25,2.45)--(0,6.4)--(7.25,2.45)--cycle;\fill[Ivory] (0,4) circle(.95);
\foreach \y/\w in {-6/8,-7/9,-8/10}{\fill[Iron] (-\w,\y) rectangle (\w,\y-.75);\draw[white,line width=.5pt] (-\w,\y)--(\w,\y);}\end{scope}}
\newcommand{\overviewplot}{%
\begin{tikzpicture}[viz,y=0.977mm]
\foreach \x/\w/\lab/\name in {0/50/a/{Prediction},52/54/b/{Evidence acquisition},108/62/c/{Integration across views}}{
\fill[Sand!24,rounded corners=2pt] (\x,12) rectangle (\x+\w,57);
\fill[Crimson] (\x+4.6,52.6) circle(2.7);\node[rc,text=white] at (\x+4.6,52.6){\lab};
\node[capR] at (\x+9,52.6){\name};}
\coverArt{11.6}{35.9}{.95}\portraitArt{38.4}{35.5}{.96}
\draw[edgeR,Iron] (20.3,35.5)--(27.6,35.5);\node[tick] at (24,38.1){by};
\node[rc,text=Clay] at (11.6,20.8){North Harbor};\node[rc,text=Teal] at (38.4,20.8){Mira Vale};
\node[rtxt] at (25,15.65){Mira Vale wrote North Harbor.};
\cityArt{65.7}{35.4}{.94}\campusArt{92.3}{35.4}{.94}
\node[rc,text=Teal] at (65.7,20.8){Linton};\node[rc,text=Iron] at (92.3,20.8){Eastport};
\node[rtxt] at (65.7,15.7){Birthplace};\node[rtxt] at (92.3,15.7){Place of study};
\fill[Crimson!6,rounded corners=1.5pt] (0,0) rectangle (106,10.7);
\node[rc,text=Crimson] at (23,7.8){The language model asks};\node[rtxt] at (23,3.3){Where was Mira Vale born?};
\draw[edgeR,dashed,Crimson] (46,5.3)--(56,5.3);\node[rc,text=Crimson] at (81,7.8){The model reads a biography};\node[rtxt] at (81,3.3){We test for a recorded birthplace.};
\fill[Crimson!7,rounded corners=3pt] (109.5,25) rectangle (139,47.6);
\fill[Teal!10,rounded corners=3pt] (139,25) rectangle (168.5,47.6);
\draw[Crimson!45,rounded corners=3pt,line width=.45pt] (109.5,25) rectangle (139,47.6);
\draw[Teal!55,rounded corners=3pt,line width=.45pt] (139,25) rectangle (168.5,47.6);
\node[rc,text=Crimson] at (121.6,44.1){Authorship};\node[rc,text=Teal] at (156.2,44.1){Birthplace};
\fill[white] (116,34) circle(6.8);\draw[Crimson] (116,34) circle(6.8);\coverArt{116}{34.4}{.43}
\fill[Teal!18] (139,34) circle(8.15);\portraitArt{139}{34}{.63}\cityArt{162}{34}{.55}
\draw[edgeR,Crimson] (123,34)--(132.4,34);\draw[edgeR,Teal] (145.8,34)--(155.2,34);
\draw[white,line width=1.15pt] (139,34) circle[radius=8.2mm];
\node[rc,text=Teal] at (139,21){Mira Vale links both views};
\node[rtxt] at (139,16.3){The user's question omits her name.};
\fill[Teal!9,rounded corners=1.5pt] (108,0) rectangle (170,10.7);\node[rtxt] at (139,7.8){Where was the author of North Harbor born?};\node[rc,text=Teal] at (139,3.2){Linton};
\end{tikzpicture}}
\newcommand{\stateplot}{%
\begin{tikzpicture}[viz]
\fill[Iron!10,rounded corners=1.5pt] (1,0) rectangle (49,36);
\fill[Sand!60,rounded corners=1pt] (4,2) rectangle (46.7,33);
\fill[white,rounded corners=1pt] (3,3) rectangle (45.7,34);
\fill[Crimson] (5.5,30.2) rectangle (19,31);\fill[Sand] (20,30.2) rectangle (43,31);
\portraitArt{13}{20.7}{.69}
\node[capR] at (22,25){Mira Vale};\node[head,text=Iron] at (22,20.6){Biography};
\foreach \y/\w in {17/21,15/17}{\fill[Rule] (22,\y) rectangle ++(\w,.8);}
\node[rtxt] at (24.5,8.5){Born in \textcolor{Crimson}{\textbf{Linton}}. Studied in\\\textcolor{Teal}{\textbf{Eastport}}.};
\draw[edgeR,Iron] (47.8,18)--(52,18)|-(56,27.2);\draw[edgeR,Iron] (52,18)|-(56,8.7);
\foreach \y/\cl/\ttl/\lbl in {27.2/Crimson/{With the model's question}/{Where was Mira Vale born?},8.7/Iron/{Without the question}/{Passage and relation names}}{
\fill[\cl!6,rounded corners=2pt] (56.5,\y-8.4) rectangle (170,\y+8.4);
\fill[\cl] (56.5,\y-8.4) rectangle (57.5,\y+8.4);
\node[capR,text=\cl] at (60,\y+2.6){\ttl};\node[rtxt,anchor=west] at (60,\y-2.5){\lbl};
\foreach \dx/\dy in {0/-2.7,0/2.7,4/0,8/2.7,8/-2.7}{\draw[\cl,line width=.65pt] (106+\dx,\y+\dy)--(110,\y);\fill[\cl] (106+\dx,\y+\dy) circle(1.22);}
\draw[edgeR,\cl] (117,\y)--(122,\y);\portraitArt{128}{\y}{.45}}
\cityArt{162}{27.2}{.59}\campusArt{162}{8.7}{.59}
\foreach \y/\cl/\rel/\name in {27.2/Crimson/{born in}/Linton,8.7/Teal/{studied in}/Eastport}{\draw[edgeR,\cl] (133.4,\y)--(154,\y);\node[rtxt] at (144,\y+2.9){\rel};\node[rc,text=\cl] at (144,\y-3){\name};}
\end{tikzpicture}}
\newcommand{\controlplot}{%
\begin{tikzpicture}[viz,y=0.84mm]
\foreach \x/\t in {34/News,53/MuSiQue,72/2Wiki}{\node[rc] at (\x,35){\t};}
\foreach \y/\name/\a/\b/\c/\cl in {28/Any type/4.7/4.0/8.5/Slate,20/Same type/9.9/7.4/12.6/Slate,12/Applicable/12.8/9.0/15.8/Sea,4/Issued/14.7/11.7/16.3/Indigo}{
\node[item,text=\cl] at (0,\y){\name};\foreach \x/\v in {34/\a,53/\b,72/\c}{
\fill[\cl!7,rounded corners=1pt] (\x-9,\y-3.6) rectangle (\x+9,\y+3.6);
\fill[\cl] (\x-8.5,\y-3.2) rectangle ++(\v,1.15);\node[rc,text=\cl] at (\x,\y+.7){\v};}}
\end{tikzpicture}}
\newcommand{\steerplot}{%
\begin{tikzpicture}[viz,y=0.707mm]
\foreach \y in {44,28,8}{\fill[Mist,rounded corners=1pt] (-.3,\y-3.5) rectangle (82,\y+3.5);}
\node[head] at (0,52){PRIOR CONTEXT};
\node[head,text=Indigo] at (25.4,52){OWN GRAPH};
\node[head,text=Sea] at (55,52){REFERENCE GRAPH};
\foreach \x in {31,62}{\foreach \z in {-5,0,5,10}{
\draw[Rule!80] (\x+1.02*\z,5)--(\x+1.02*\z,48);\node[tick] at (\x+1.02*\z,1.8){$\z$};}
\draw[Slate,line width=.55pt] (\x,5)--(\x,48);}
\foreach \y/\lab/\m/\lo/\up/\n/\l/\u in {44/News/5.0/1.5/8.7/-1.2/-3.6/1.4,36/2Wiki/4.6/2.3/7.0/0.9/-1.7/3.4,28/MuSiQue/1.1/-1.0/3.2/-3.8/-6.0/-1.7,16/Questions only/7.1/2.1/12.8/1.0/-3.0/5.4,8/Facts only/-1.3/-3.6/1.0/-1.5/-3.7/0.8}{
\node[item] at (0,\y){\lab};
\foreach \x/\v/\a/\b/\hue in {31/\m/\lo/\up/Indigo,62/\n/\l/\u/Sea}{
\draw[\hue,line width=1pt] (\x+1.02*\a,\y)--(\x+1.02*\b,\y);
\foreach \w in {\a,\b}{\draw[\hue] (\x+1.02*\w,\y-1.1)--(\x+1.02*\w,\y+1.1);}
\filldraw[\hue,draw=white,line width=.5pt] (\x+1.02*\v,\y) circle[radius=1.08mm];
\node[pts,text=\hue] at (\x+19.7,\y){$\v$};}}
\draw[Rule] (0,22)--(82,22);\node[head,fill=white,inner xsep=1pt] at (0,22){NEWS ABLATIONS};
\end{tikzpicture}}
\newcommand{\rankplot}{%
\begin{tikzpicture}[viz,y=0.705mm]
\node[head] at (0,32){Question source};
\foreach \z/\cl/\name/\a/\b/\c in {35/Indigo/MuSiQue/9.8/-7.0/3.6,65/Sea/2Wiki/6.5/1.5/2.6}{
\node[rc,text=\cl] at (\z,32){\name};
\foreach \val in {-10,-5,0,5,10}{\draw[Rule] (\z+1.02*\val,4)--(\z+1.02*\val,28);\node[tick] at (\z+1.02*\val,1.5){$\val$};}
\draw[Slate] (\z,4)--(\z,28);
\foreach \y/\val in {24/\a,16/\b,8/\c}{
\ifdim\val pt<0pt \def\hueR{Iron}\else\def\hueR{\cl}\fi
\fill[\hueR!23,rounded corners=.7pt] (\z,\y-2.4) rectangle (\z+1.02*\val,\y+2.4);
\fill[\hueR] (\z+1.02*\val,\y) circle[radius=.97mm];\ifdim\val pt<0pt \node[rc,text=\hueR] at (\z+1.02*\val-5.15,\y){$\val$};\else\node[rc,text=\hueR] at (\z+1.02*\val+5.05,\y){$+\val$};\fi}}
\foreach \y/\t in {24/Q-PAIR graph,16/Plain triples,8/Benchmark}{\node[item] at (0,\y){\t};}
\end{tikzpicture}}

\newcommand{\viewci}[4]{\begin{tikzpicture}[x=1.9mm,y=.69mm,baseline=-.65ex]
\path[use as bounding box] (-3,-2.55) rectangle (11,2.55);
\draw[Rule,line width=.35pt] (-3,0)--(11,0);\draw[Slate,line width=.55pt] (0,-2.5)--(0,2.5);
\draw[#1,line width=1pt] (#2,0)--(#4,0);\foreach \a in {#2,#4}{\draw[#1] (\a,-.8)--(\a,.8);}
\filldraw[draw=white,fill=#1,line width=.45pt] (#3,0) circle[radius=1.12mm];\end{tikzpicture}}

\title{\fontsize{19}{25}\selectfont Q-PAIR: \underline{Q}uestions as \underline{P}redictions for \underline{A}cquiring and\\\underline{I}ntegrating \underline{R}elational Evidence in Symbolic World Models}
\hypersetup{pdftitle={Q-PAIR: Questions as Predictions for Acquiring and Integrating Relational Evidence in Symbolic World Models}}
\author{Aniruddha Chattopadhyay\textsuperscript{1}\qquad Ashraf Abdul-Muumin\textsuperscript{2}\qquad Kaushik Roy\textsuperscript{2}}
\affiliations{\textsuperscript{1}PVX Partners\qquad\textsuperscript{2}The University of Alabama\hspace{1.25em}\textcolor{Slate!45}{\rule[-0.14em]{0.45pt}{0.93em}}\hspace{1.25em}\mbox{\sffamily\bfseries\href{https://kauroy1994.github.io/Q-PAIR/}{\faGlobe\enspace Project website}\hspace{1.25em}\href{https://github.com/kauroy1994/Q-PAIR}{\faGithub\enspace GitHub}}}

\begin{document}
\twocolumn[{
\begin{paperheader}
\begin{abstract}
\textbf{Abstract.} In multi-hop question answering, an agent must combine facts from different passages to answer a user's question. As the agent builds a world model from these passages, its predictions can influence which facts it records. Greater agreement between predictions and recorded facts may therefore reflect better anticipation or more selective evidence acquisition. We introduce \textbf{Q-PAIR}, a framework for learning symbolic world models from successive documents. As a language model builds a knowledge graph, it generates its own open questions about missing information. Each open question predicts that a later passage will supply that information. In Q-PAIR, these questions guide evidence acquisition by identifying which facts to record from later passages. To answer new questions, the model integrates evidence across passages by linking facts that share an entity. The model reads the same 609 news articles twice in publication order, building one graph without access to earlier facts and open questions and another with both. In the first graph, later entries answer the model's questions 2.9 points more often than plausible alternatives about the same entities. In the second, this gap is 7.9 points. Evaluating both sets of questions against the first graph, we find no clear improvement in prediction. This pattern suggests that prior context helps the model identify and record relevant facts. On MuSiQue and 2WikiMultiHopQA, indexing facts by the questions they answer improves accuracy on independently written multi-hop questions. We group similar relations into 12 graph views. When shared entities link the supporting passages, following those entities across views yields more accurate answers than searching each view separately. Together, these findings show how a symbolic world model can use its own questions to guide learning and combine evidence across documents to answer users' questions.
\end{abstract}
\par\vspace{5pt}\centering\overviewplot\par
\captionsetup{hypcap=false}
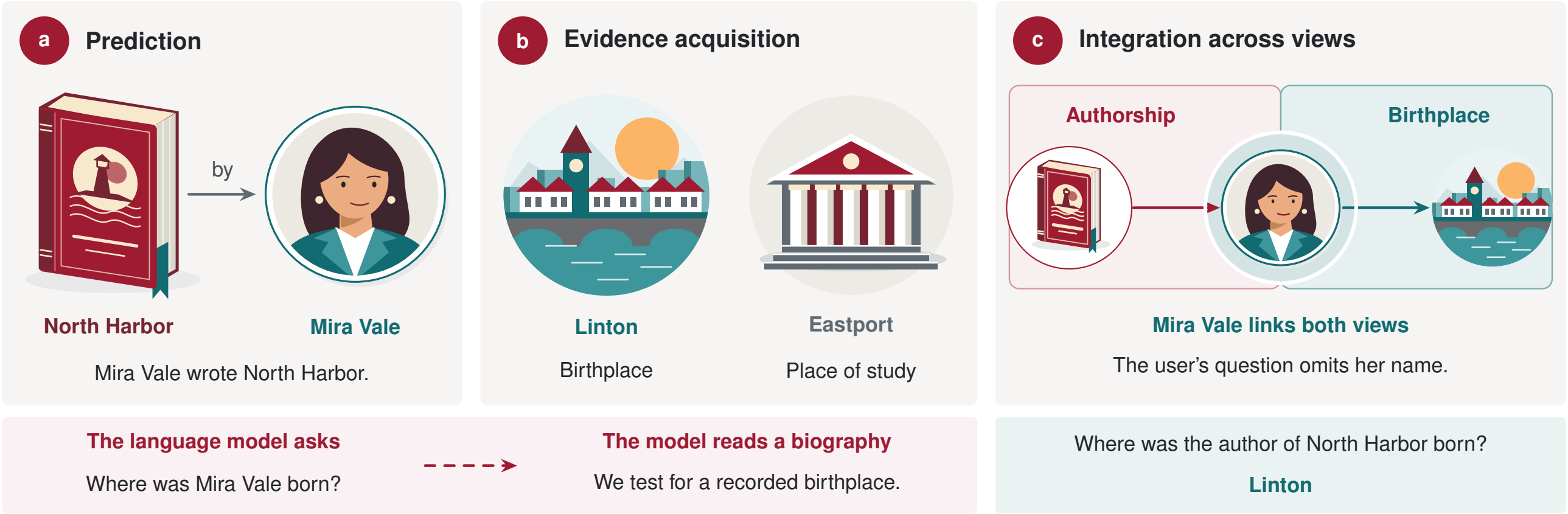
\captionof{figure}{\textbf{Evidence acquisition and integration in Q-PAIR.} (a) After reading in a book review that Mira Vale wrote \emph{North Harbor}, the language model asks, \emph{Where was Mira Vale born?} (b) We show the model the same biography with or without that question and check whether it records Linton as her birthplace. (c) A user asks where the author of \emph{North Harbor} was born. Q-PAIR joins the authorship and birthplace facts through Mira Vale, an entity the user does not name. The example is fictional.}\label{fig:opening}
\end{paperheader}
}]
\begingroup
\setlength{\abovedisplayskip}{2.5pt plus 1pt minus 1pt}
\setlength{\belowdisplayskip}{2.5pt plus 1pt minus 1pt}
\setlength{\abovedisplayshortskip}{2pt plus 1pt}
\setlength{\belowdisplayshortskip}{3pt plus 1pt}
\setlength{\textfloatsep}{7pt plus 1pt minus 2pt}
\setlength{\dbltextfloatsep}{8pt plus 2pt minus 2pt}
\setlength{\floatsep}{7pt plus 1pt minus 1pt}
\setlength{\dblfloatsep}{6pt plus 1pt minus 1pt}
\renewcommand{\arraystretch}{0.91}
\captionsetup{skip=3pt}
\section{Introduction}\label{sec:intro}
In multi-hop question answering, an agent must combine facts from different passages to answer a user's question. When the agent builds a world model as it reads, the answer depends on which facts it records and how it connects them. World models enable agents to predict future observations from past experience~\citep{ha,dream,dynalang}. These predictions can guide evidence acquisition by helping the agent decide which facts to record. An agent that expects to learn a particular property of an entity can use that expectation to identify relevant evidence in a new observation. The resulting representation may consequently agree more often with the agent's predictions even when the observations themselves are held fixed. Distinguishing accurate anticipation from selective evidence acquisition is important for determining what an improvement in predictive performance implies about the agent's understanding of its environment~\citep{vafa}.

We study this distinction in agents that learn from a sequence of documents. Each observation is a passage of text. A symbolic world model represents the facts extracted from these passages in a knowledge graph, where nodes denote entities and labeled edges denote relations between them~\citep{text,ari}. The agent integrates evidence across passages by linking facts that share an entity. Together, these facts can answer a question that neither passage answers on its own.

Prior research has examined which questions readers ask as a text unfolds~\citep{wu} and how questions generated from a passage help a system retrieve it later~\citep{nog,paq,hop}. We introduce \textbf{Q-PAIR}, a framework for learning symbolic world models from successive documents. In Q-PAIR, a language model generates its own \emph{open questions} about information missing from each passage. An open question specifies an entity and a relation whose value remains unknown. Each open question predicts that a later passage will supply that value. In \cref{fig:opening}, the model learns from a review that Mira Vale wrote \emph{North Harbor} and asks where Vale was born. Q-PAIR can use this prediction to guide evidence acquisition. Vale's biography reports both her birthplace and where she studied. Presenting the earlier question when the model reads the biography may increase the chance that it records her birthplace. We therefore process the same documents twice, building a separate graph each time. In one condition the model receives relevant facts and open questions from earlier passages. In the reference condition the model receives neither. Within each graph, we compare the rate at which later entries answer the model's questions with the rate for plausible alternatives about the same entities. To test whether context improves prediction, we hold the evidence fixed by checking both sets of questions and their alternatives against the reference graph.

Recording Vale's birthplace answers the model's open question. A user, however, may ask \emph{Where was the author of North Harbor born?} The question names the novel but omits Vale's name. The biography names Vale but omits the novel. To answer the user's question, the agent integrates evidence from the review and the biography by linking both facts through Vale. For retrieval, Q-PAIR generates questions that each passage already answers. It uses each \emph{answered question} to index the facts that support its answer. We group facts into 12 \emph{views} by clustering their relation names according to semantic similarity. Each fact belongs to one view, but an entity can appear in several. Both search methods can retrieve initial matches from any view. Separate searches follow shared entities only within each match's view. A \emph{cross-view join} lets the search follow Vale from the review's authorship fact in one view to the biography's birthplace fact in another. We compare these methods on the same graph using independently written multi-hop questions~\citep{mu,wiki}. When an intermediate answer can supply the name of the connecting entity, we test the additional benefit of expanding the search through shared entities at each step. Finally, the agent can generate test questions from the paths in its graph. By construction, the generating graph already contains the facts used to write these questions. We therefore test how reliably such questions predict which retrieval system will perform best on independent questions.
\paragraph{Research questions.} We organize the study around five questions.\quad\textbf{RQ1.} Do later graph entries answer the model's open questions more often than plausible alternatives about the same entities?\quad\textbf{RQ2.} Do earlier questions help the model predict what later passages will reveal, record facts that answer its questions, or both?\quad\textbf{RQ3.} Does making facts searchable by the questions they answer improve accuracy on user questions?\quad\textbf{RQ4.} When does joining relation views improve answer accuracy? How much does expansion through shared entities contribute when retrieval can use intermediate answers?\quad\textbf{RQ5.} Do we select the same retrieval systems when we test them on questions generated from the graph and on questions written independently of it?

\begin{figure}[!t]
\begin{contributionsbox}
\textbf{Contributions.}\par\noindent\textbf{1.} We evaluate each reading's predictions against its own graph and a common reference graph. Our news experiment suggests that earlier questions guide evidence acquisition by helping the model identify and record relevant facts.\par\textbf{2.} On MuSiQue and 2WikiMultiHopQA, indexing facts by the questions they answer improves accuracy. When shared entities link the supporting passages, joining views outperforms searching each view separately.\par\textbf{3.} We show that changing the graph used to generate test questions can reverse the ordering of two systems on the MuSiQue question answering benchmark. We quantify the consequences for eight decisions about construction and retrieval.
\end{contributionsbox}
\end{figure}
The rest of the paper is organized as follows. \Cref{sec:related,sec:setting} review prior work and define the tasks. \Cref{sec:model,sec:protocol,sec:exp} describe Q-PAIR, the hypotheses, and the experiments. \Cref{sec:results} reports the results. \Cref{sec:discussion,sec:limits,sec:conclusion} discuss their implications and scope.

\section{Related Work}\label{sec:related}
\paragraph{Prediction and representation.}
World models learn regularities in the observations that follow an agent's actions~\citep{ha,dream}. Dynalang uses linguistic descriptions alongside visual observations to predict how an environment will evolve~\citep{dynalang}. For environments described in text, Ammanabrolu and Riedl~\citep{text} represent changes in state as updates to a knowledge graph. AriGraph associates facts with the episodes in which an agent learned them~\citep{ari}.Chattopadhyay et al.~\citep{mgs} treat a language model as a symbolic system in which natural language is the symbolic layer. These distinctions between events, observations, and recorded facts matter for evaluation. Vafa et al.~\citep{vafa} study the extent to which predictive success implies a coherent model of the underlying environment. We study how predictions guide evidence acquisition and how the agent integrates that evidence to answer multi-hop questions.
\par\noindent\textbf{Anticipating evidence.}\enspace Forecasting benchmarks ask a model to predict the outcome of an unresolved event~\citep{forecast}. StreamingQA measures how well a system answers questions as information becomes available~\citep{stream}. Research on questions that arise during reading examines which information readers consider salient~\citep{wu}. Our prediction target is the availability of evidence for a specified relation. A model can anticipate that a report will identify an election winner without predicting who will win. For established facts, prior exposure to the answer offers another possible explanation~\citep{time}. We therefore test whether the model can supply an answer from the question alone.
\par\noindent\textbf{Access to recorded evidence.}\enspace Retrieval-augmented generation conditions a model on evidence selected for each query~\citep{rag}. Document expansion and PAQ use generated questions to associate evidence with the language of potential queries~\citep{nog,paq}. HopRAG uses questions to link passages~\citep{hop}. HippoRAG and HippoRAG~2 exploit graph structure to retrieve related evidence~\citep{hip,hip2}. Relation normalization can group different expressions of a predicate under one name~\citep{edc}. On a fixed graph, indexing facts by the questions they answer changes which facts a query retrieves first. Cross-view joins let the search follow shared entities from those facts to facts in other views.
\par\noindent\textbf{Integration and evaluation.}\enspace IRCoT interleaves retrieval and reasoning~\citep{ircot}, Self-RAG learns when to retrieve evidence and assess its relevance~\citep{selfrag}, and StructRAG selects a representation for inference~\citep{struct}. An intermediate answer can identify an entity that a graph search could also reach through a join. We evaluate the contribution of graph expansion under both retrieval procedures. PhantomWiki generates reasoning tasks from a controlled knowledge base~\citep{phantom}. We vary the graph used to generate evaluation questions while retaining the same answering systems, allowing us to measure how the source of the questions affects system selection.

\section{Problem Setting}\label{sec:setting}
We study how predictions guide evidence acquisition during reading and how the agent integrates evidence across views to answer multi-hop questions.
\subsection{Prediction of future evidence}
We divide documents into passages and present the passages to the agent in $T$ batches $D_0,\ldots,D_{T-1}$. Each passage $p$ has a known source and a batch number $b(p)$. We use $D_{\le t}$ and $D_{>t}$ for the passages observed through batch $t$ and those that follow it, respectively. At the end of batch $t$ the agent has access to all passages in $D_{\le t}$. The sequence of documents is fixed before the experiment begins. Consequently, the agent can influence which facts it records in its knowledge graph but cannot influence which documents arrive. We study predictions about the information in the remaining documents. Let $e$ be an entity mentioned in a passage and let $r$ be a relation whose value the passage leaves unspecified. An open question $q=(e,r,?)$ expresses the prediction that some subsequent passage will supply a value $v$ for that relation. We define the target as
\begin{equation}\label{eq:target}
 Z_t(q)=\mathbf{1}\{\exists p\in D_{>t},\ v\!:\ p\models r(e,v)\}.
\end{equation}
The indicator $Z_t(q)$ equals one if at least one passage after batch $t$ supplies a value for $r$ and zero otherwise. Here $p\models r(e,v)$ means that the passage attributes value $v$ to entity $e$ in the sense specified by the question. The wording is retained so that two questions using the same predicate can differ in their temporal or contextual qualifications. The existential quantifier over $v$ in \cref{eq:target} determines what constitutes a successful prediction. After reading about a pending trial, the model may ask how the court will rule. A subsequent article reporting either verdict would resolve the question. Predicting the verdict itself would require specifying its value in advance. The distinction also applies to established facts. In \cref{fig:opening}, the model predicts that a later passage will identify Vale's birthplace. It leaves the city unspecified.

\subsection{Verification against recorded facts}
We call the language model that converts passages into facts the \emph{extractor}. It represents each fact by a triple $(s,r,o)$ with a subject $s$, a relation $r$ (also called a predicate), and an object $o$. In $(\text{Mira Vale},\text{born in},\text{Linton})$, the object is a city. An object can also be a date, number, or other literal value. We keep the source of each triple to determine whether the extractor recorded it after the model posed a particular question. For the example in \cref{fig:opening}, the biography states Vale's birthplace. The extractor might record only where she studied. Even if it records both locations, a search may return only the place of study. We therefore distinguish three events. A passage can supply an answer, the model can encode that answer as a fact, and the retrieval procedure can return the fact for verification. We use an answer supported by a retrieved fact as evidence for the prediction in \cref{eq:target}. An unresolved question can arise at any of these three stages.

After the final batch, the agent integrates evidence across passages to answer a user's question. In our example it must connect Vale's birthplace to her authorship of \emph{North Harbor}. A benchmark provides a reference answer and identifies supporting passages. We measure separately whether the search returns all these passages and whether the generated answer is correct. Comparing these outcomes distinguishes access to supporting evidence from successful use of that evidence.

\section{Learning and Using a Symbolic World Model}\label{sec:model}
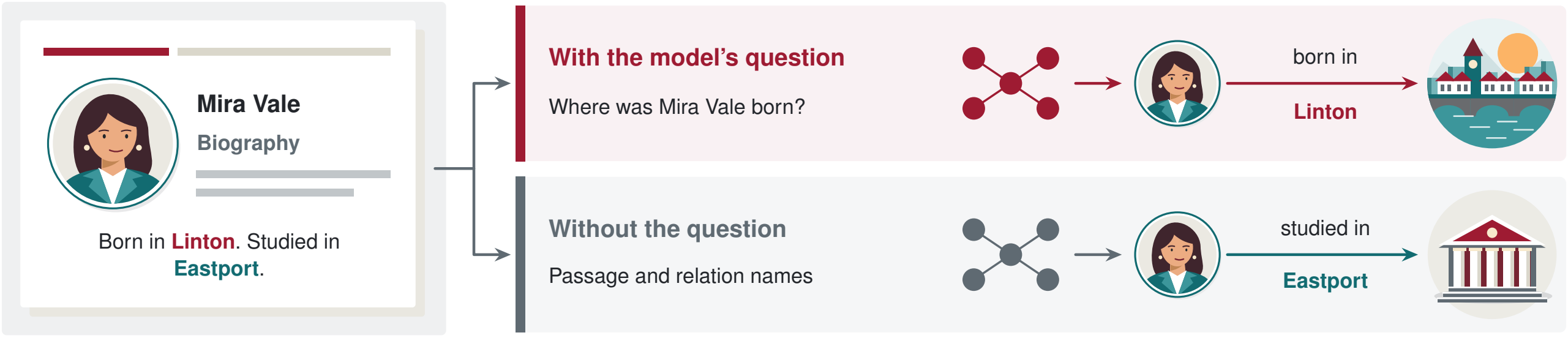
\wideplot{\stateplot}{\textbf{How earlier questions guide evidence acquisition in Q-PAIR.} In both conditions the language model receives the same biography and list of relation names. In the upper example, we also include the question the model generated after reading the book review, \emph{Where was Mira Vale born?} Both illustrative outputs mention Vale, but only the upper output records her birthplace.}{fig:state}
\subsection{Recording facts and predictions}
In Q-PAIR, the graph $G_t$ stores facts extracted through batch $t$. The agent maintains a question log $E_t$ containing open questions and an index $A_t$ that maps answered questions to the facts supporting their answers. If $\mathcal V$ contains entities and literal values and $\mathcal R$ denotes the set of relation names, the symbolic state and the two types of triples satisfy
\begin{equation}\label{eq:state}
\begin{aligned}
 S_t&=(G_t,E_t,A_t), & G_t&\subseteq\mathcal V\times\mathcal R\times\mathcal V,\\
 && E_t&\subseteq\mathcal V\times\mathcal R\times\{?\}.
\end{aligned}
\end{equation}
Together, the graph, the question log, and the index constitute the symbolic state that Q-PAIR maintains. The sets in \cref{eq:state} describe the triples before we attach source information. For repeated observations of a fact, the system retains each source and batch number. For every open question it preserves the wording, subject, relation, expected object type, and time of issue even after a subsequent passage supplies an answer. The extractor generates up to six questions it can answer from the passage and up to three open questions about the entities the passage mentions. For each question, it specifies a relation and the types of its subject and object, such as person and city. For an answered question, it supplies one or more triples supported by the passage. For an open question, it leaves the object unspecified. One model call produces all these fields. The instructions to the model, or prompt, include up to 80 of the most frequent predicates from previous batches to encourage the use of consistent names across documents. \Cref{app:prompts} gives the instructions and a worked example.

\subsection{Prior context during evidence acquisition}
The reading policy determines which earlier facts and open questions the extractor sees as it reads a new passage. The reference policy ($0$) provides the text and the list of predicate names. The full-history policy ($H$) also provides up to 20 earlier facts and eight open questions. We represent each fact, question, and passage by a numerical vector called an embedding. We rank facts and questions separately by the cosine similarity of their vectors to the passage vector. The prompt asks the model to record answers to earlier questions whenever the passage supplies them. It also asks the model to consider what is already known when proposing new questions. Two additional policies isolate the information in the prompt. Policy $Q$ supplies the earlier questions and their instructions while omitting the earlier facts. Policy $F$ supplies the earlier facts and their instructions while omitting the questions. \Cref{fig:state} illustrates the comparison between $Q$ and the reference policy. For policy $h$, write $C_h$ for the information retrieved from state $S^h_{t-1}$, $P_{t-1}^h$ for the predicate list of that policy, and $L$ for the language model performing extraction. We collect the passage records $B_t^h$ before applying the update $U$ to obtain the next state,
\begin{align}
 B_t^h &= \{L(p,P_{t-1}^h,C_h(p,S^h_{t-1})) : p\in D_t\},\label{eq:read}\\
 S_t^h &= U(S_{t-1}^h,B_t^h).\label{eq:write}
\end{align}
Every call in \cref{eq:read} uses the state at the same batch boundary. The update in \cref{eq:write} adds new facts, indexes them by the questions they answer, and updates the predicate counts. An observation can influence extraction beginning with the next batch. The order in which parallel calls finish therefore cannot change the context supplied to another call in the batch.

\subsection{Finding facts that answer a new question}
To answer a user's question, a second language model, the \emph{reader}, receives evidence retrieved from the completed graph. The system embeds the query, ranks facts by cosine similarity to its embedding, and retains up to 15 matches. These initial matches are called seeds. A second search ranks the answered questions in $A_{T-1}$ by their similarity to the query. We add the facts associated with the 15 most similar answered questions, or all available matches if fewer exist. We refer to the configuration that uses both searches as \emph{indexed Q-PAIR}. A fact can enter through either search. Removing the second index preserves every fact while changing how a user question can reach it.

\subsection{Integrating evidence across views}\label{sec:joinmodel}
In \cref{fig:opening}, either index can retrieve the authorship fact. The search can then follow Vale's name to her birthplace even though the user names only the book. To test the contribution of cross-view joins, we group facts into views by relation and vary whether the search can follow shared entities across views. We group predicate names into 12 clusters by cosine similarity of their embeddings. We use spherical $k$-means, weighting each predicate by its frequency. If $c(r)$ denotes the cluster of predicate $r$, then view $V_k$ contains the following facts from the completed graph,
\begin{equation}\label{eq:view}
 V_k=\{(s,r,o)\in G_{T-1}:c(r)=k\},\quad k=1,\ldots,12.
\end{equation}
Each fact belongs to one view under \cref{eq:view}, whereas an entity can appear in many views. A join uses equality of the entity in two facts to retrieve one from the other. We permit the shared entity to occur as either argument. We restrict it to entities that occur in at most 60 facts (degree at most 60) to limit the number of candidates contributed by frequently occurring names. Let $N(f)$ contain the facts sharing an eligible entity with seed $f$ and let $v(f)$ be its view. We denote the neighbors added by search policy $m$ by $J_m(f)$,
\begin{equation}\label{eq:join}
 J_m(f)=\begin{cases}
 \varnothing & m=0,\\
 \{g\in N(f):v(g)=v(f)\} & m=S,\\
 N(f)& m=M.
 \end{cases}
\end{equation}
The no-join policy ($m=0$) keeps only the seeds. Policy $S$ searches each view separately, following shared entities only within the seed's view. Policy $M$ merges the views at query time, allowing the search to follow shared entities into other views as well. Even under $S$, the initial search can retrieve seeds from any view. Comparing $M$ and $S$ in \cref{eq:join} therefore isolates the contribution of cross-view joins. We score a neighboring fact by averaging its similarity to the query and the score of the seed that reached it. The reader receives up to 25 ranked facts and five source passages. A new neighbor can displace an existing candidate. A larger set of reachable facts therefore need not improve the final answer.
\enspace\textbf{Other ways to obtain the connecting entity.}\enspace A language model can decompose a user question into a plan of up to four subquestions. After each step, the reader's answer replaces the corresponding variable in subsequent searches. In our example the first step identifies Mira Vale and the next query names her directly. We also study an offline index that stores pairs of connected facts from distinct passages. At query time, the 15 most similar pairs supply additional seeds. Under a plan, the limits of 25 facts and five passages apply at each step. The offline index uses one search with those limits.

\section{Hypotheses and Evaluation Protocol}\label{sec:protocol}
\subsection{Predicting the availability of evidence}
\noindent\textbf{H1.}\enspace We hypothesize that later facts more often answer an open question generated by the extractor than another plausible question about the same entity. We call the model's original question the \emph{issued question}. We construct a \emph{control} after extraction, so the extraction instructions never include the constructed control. We select a question the model asked about a different subject and relation, substitute the original subject's name, and assign it the same batch number. For example, if the model asked where Mira Vale was born, the control might ask where she studied. We compare three ways of choosing the alternative. The first allows any subject type. The second matches the subject type, such as person. The third also requires that a true answer could exist for this specific subject. A second language model checks applicability using the subject name and question alone. We take the first applicable alternative among up to eight draws, obtaining a match for 97--99\% of questions.
\enspace\textbf{Observable outcome.}\enspace Let $j$ identify the reading policy used to build the graph we search. For each question $q$ about entity $e$ from batch $t$, we collect all later facts with $e$ as subject or object. We rank them by similarity to $q$. A language model, the \emph{checker}, receives up to 30 of the highest ranked facts. We call the question \emph{fulfilled} if the checker identifies a fact that supplies the requested value. We set $Y_t^j(q)=1$ in that case and zero otherwise. Unlike the document-level target $Z_t(q)$, this outcome depends on which facts enter the graph and reach the checker. For pair $i$, let $q_i$ be the question issued under policy $h$ in batch $t_i$ and $c_i$ its control. We include $i$ in $I_{hj}$ if the graph built under $j$ contains any later fact about their shared subject. We call the difference in fulfillment rates the \emph{matched gap}, measured in percentage points,
\begin{equation}\label{eq:gap}
 g_{hj}=\frac{100}{|I_{hj}|}\sum_{i\in I_{hj}}\big[Y^j_{t_i}(q_i)-Y^j_{t_i}(c_i)\big].
\end{equation}
A positive value of $g_{hj}$ in \cref{eq:gap} favors the model's choice. This comparison conditions on a later occurrence of the subject. On news, 31.5\% of issued questions satisfy that condition. Predicting which entities will reappear is a separate task.

\subsection{Testing prediction and evidence acquisition}
\noindent\textbf{H2.}\enspace We hypothesize that showing the extractor earlier questions increases the matched gap on the graph it builds. Prior context can influence both what the model predicts and which facts it records. The baseline $g_{00}$ compares questions generated under the reference policy with their controls using facts recorded under that same policy. We compare each policy $h$ with this baseline in two ways,
\begin{align}
 D_{\rm own}(h)&=g_{hh}-g_{00},\label{eq:own}\\
 D_{\rm ref}(h)&=g_{h0}-g_{00}.\label{eq:ind}
\end{align}
In \cref{eq:own}, we check each policy's questions against the facts that policy records. In \cref{eq:ind}, we check both sets against the reference graph, which the extractor built without earlier facts or open questions. A gain on the reference graph would suggest better prediction. A gain only on the model's own graph would be consistent with more selective evidence acquisition. Because the choice of graph can also change which subjects recur, we report the eligible populations in \cref{app:controls}.
\enspace\textbf{Diagnostic for prior knowledge.}\enspace A model may anticipate that a document will report a value it can already supply. For each fulfilled question, including controls, we ask the extraction model to answer from the question alone. Let $K(q)=1$ if a judge finds this answer equivalent to the recorded value and zero otherwise. Omitting the time and graph indices, we write
\begin{equation}\label{eq:split}
 Y(q)=Y(q)K(q)+Y(q)\big(1-K(q)\big).
\end{equation}
Both terms are zero for an unfulfilled question. Computing \cref{eq:gap} separately for the two terms in \cref{eq:split} identifies the part of the difference associated with answers available in isolation. Agreement can reflect either recall or inference.

\subsection{Testing retrieval and integration across views}\label{sec:joinest}
\noindent\textbf{H3.}\enspace We hypothesize that indexing facts by the questions they answer improves accuracy by letting a user query retrieve facts through similar questions. We compare accuracy with and without this index on exactly the same graph, keeping the reader and expansion policy fixed.\quad\textbf{H4.}\enspace We hypothesize that joining views improves accuracy when the graph connects the passages needed for an answer. A shared entity can then provide access to a second passage even when the initial search retrieves facts from only one passage. To define connectivity independently of retrieval, we form a graph whose vertices are the annotated supporting passages for each benchmark question. Two vertices are adjacent if their extracted facts share an entity of degree at most 60. A question is \emph{linked} when it has at least two supporting passages and a path links every pair of those passages. The annotations are used only for analysis. A connecting path can lie entirely within one view. Let $a_{im}$ equal one for a correct answer to question $i$ under search policy $m$ and zero otherwise. We estimate the accuracy change due to cross-view expansion on question set $I$ as
\begin{equation}\label{eq:delta}
 \Delta_{M,S}(I)=\frac{100}{|I|}\sum_{i\in I}(a_{iM}-a_{iS}).
\end{equation}
We compute \cref{eq:delta} on the entire benchmark and on the linked subset. Comparing $M$ with the seed-only policy measures the combined contribution of expansion within and across views. For a multi-step plan, we compare $M$ with $m=0$ at each step. Both procedures substitute earlier answers into subsequent queries. Neither automatically adds facts about those answers. The incremental value of precomputation is the difference between merged retrieval with and without the offline path index.

\subsection{Testing the choice of evaluation questions}\label{sec:self}
\noindent\textbf{H5.}\enspace We hypothesize that questions generated from a graph can identify which retrieval systems perform best on independent questions. Let $A(s,P_a)$ denote the proportion of questions in set $P_a$ from source $a$ that system $s$ answers correctly. For candidate $s$ and incumbent $s'$ we compute
\begin{equation}\label{eq:ranking}
 d_a(s,s')=100\big[A(s,P_a)-A(s',P_a)\big].
\end{equation}
We rank ten systems by accuracy and compare eight pairs. The planned criteria require a rank correlation of at least 0.7 on each benchmark and agreement on at least 12 of 16 decisions across benchmarks, with no opposing choices. A 95\% interval for \cref{eq:ranking} entirely above zero favors the candidate. An interval below zero favors the incumbent. Otherwise we defer the choice. We compare these decisions and the rankings across question sources (\cref{app:decision}).

\section{Experimental Setup}\label{sec:exp}
\subsection{Documents and evaluation populations}
MultiHop-RAG~\citep{news} supplies 609 news articles published from September through December 2023. We retain their publication order. For MuSiQue~\citep{mu} and 2WikiMultiHopQA (2Wiki)~\citep{wiki}, we use the Wikipedia passage collections from HippoRAG~2~\citep{hip2}. We divide each collection into ten batches and use the same ordering for every reading policy. The Wikipedia collections use a fixed random order. All three collections test whether open questions predict what later passages will reveal. The news articles also preserve the chronology of reporting.
\begin{table}[t]
\centering\smalltab
\caption{\textbf{Observation streams.} Pairs count model questions and their controls in the main prediction test. Each Wikipedia benchmark also has 1,000 user questions.}\label{tab:corpora}
\begin{tabular*}{\linewidth}{@{\extracolsep{\fill}}llrr@{}}
\toprule\thd{Corpus}&\thd{Order}&\thd{Passages}&\thd{Pairs}\\\midrule
News&Publication date&4,574&3,145\\
MuSiQue&Random&11,656&2,918\\
2Wiki&Random&6,119&2,303\\\midrule
Total&&22,349&8,366\\\bottomrule
\end{tabular*}\end{table}
We test H1 on open questions from the reference policy. We first compare the three controls using 600 questions per collection. We then fix the applicability criterion and draw a separate sample excluding the initial questions (\cref{tab:corpora}). Questions from batches 0--8 are eligible because each has at least one subsequent batch in which an answer could appear. We separately examine the effect of excluding answers that repeat the subject's name and triples that relate the subject to itself. For H2 we retain this exclusion and use batches 1--8, since the model has no history in batch 0.

\subsection{Models and answer evaluation}
In Q-PAIR, DeepSeek-V4.1-Flash converts passages into questions and triples. We repeat the news experiment with Qwen3.5-9B and DeepSeek-V4-Pro. Gemini Embedding 2 provides the vectors for search and clustering. Claude Haiku 5.5 checks applicability and fulfillment, evaluates answers given without documents, and grades the reader's responses to user questions. GPT-6-Luna generates answers in every retrieval condition. \Cref{app:config} reports the model settings and the evidence available to each model. To test retrieval (H3) and integration across views (H4), we use 1,000 independently written multi-hop questions with reference answers from each Wikipedia benchmark. The judge accepts an answer if it expresses the same value as the reference. Our text baseline, \emph{dense retrieval}, selects the five or ten passages closest to the query in embedding space. We also give the reader either the question alone or the annotated supporting passages. A separate graph baseline extracts up to 12 triples per passage directly, without generating questions.

\subsection{Evaluation on generated questions}
For H5 the extractor writes a multi-hop test question from two facts $(x,r_1,e)$ and $(e,r_2,o)$ in different passages. In \cref{fig:opening}, $x$ is the book, $e$ the author, and $o$ the city. The question must name $x$ while leaving the reader to infer $e$ and answer with $o$. We exclude items naming $e$ or $o$ and require that the reader recover $o$ from the two passages. For each benchmark we select 400 paths for which the model asked an open question about $e$ while reading the first passage and 200 other paths from the reference graph. A graph built by direct triple extraction supplies a separate 200 items. Every system answers the same questions within each set.

\subsection{Uncertainty and interpretation}
We compute 95\% bootstrap intervals using 5,000 resamples. We resample subjects for fulfillment and questions for accuracy, preserving the pairing between systems. Questions about a subject remain together. For comparisons between graphs we resample the same subjects from the union of both populations. For H1 the mean gives equal weight to each collection. To measure agreement between the two system rankings we use Spearman correlation, assigning average ranks to ties. We resample each question set independently 2,000 times and keep all systems paired within a set. Intervals condition on the observed graph builds. \Cref{app:stats} distinguishes the tests specified before the corresponding runs from exploratory analyses, including the tests on the reference graph with questions generated under other policies and the analysis of answers produced without documents. We report pointwise intervals for individual comparisons.

\section{Results}\label{sec:results}
\researchq{1}{RQ1. Prediction of subsequent evidence}
Questions about a person and a city differ in the kinds of answers they admit. To establish how much this affects the test of H1, we hold the model's questions fixed and vary the restrictions on the alternatives. In the initial news sample, the checker finds answers to 14.7\% of the model's questions in later graph entries. The checker identifies answers to 4.7\% of alternatives drawn without regard to subject type, 9.9\% of alternatives matched by type, and 12.8\% of those that also apply to the individual entity (\cref{fig:controls}).

\begin{figure}[t]
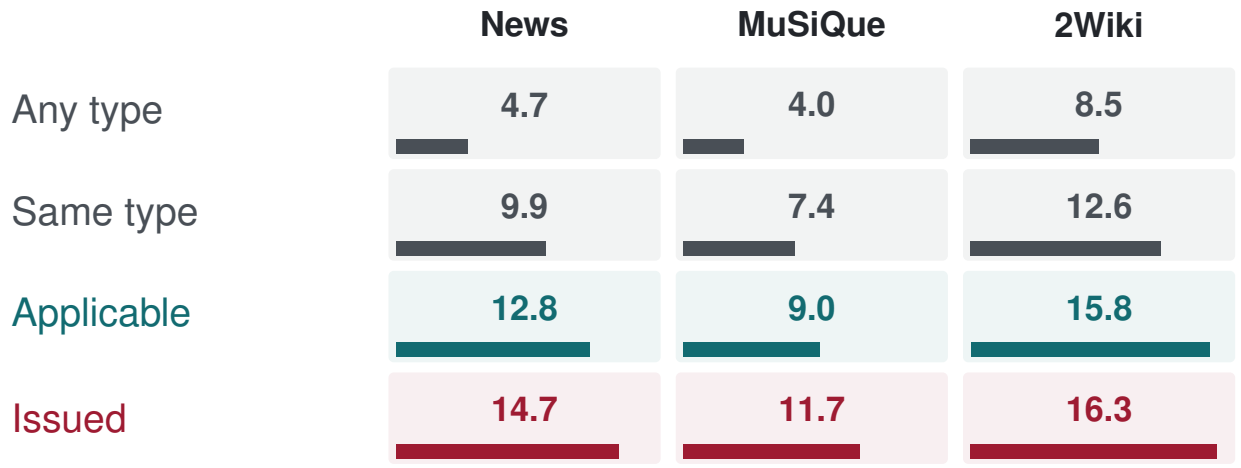
\centering\controlplot\par
\caption{\textbf{Fulfillment rates by choice of control.} The bars show the percentage of questions answered by later facts. Within each collection the same 600 issued questions are compared with three sets of alternatives.}\label{fig:controls}\end{figure}
\begin{table}[t]\centering\smalltab
\caption{\textbf{Open questions from the reference policy.} The gap is the issued rate minus the control rate in percentage points. We bootstrap subjects for the 95\% intervals and weight collections equally in the mean.}\label{tab:fresh}
\begin{tabular*}{\linewidth}{@{\extracolsep{\fill}}lrrr@{}}\toprule
\thd{Corpus}&\thd{Issued (\%)}&\thd{Control (\%)}&\thd{Gap [95\% interval]}\\\midrule
News&11.9&10.5&$+1.4\ [ -0.5,+3.3]$\\
MuSiQue&10.7&11.0&$-0.3\ [ -1.7,+1.2]$\\
2Wiki&13.8&12.1&$+1.7\ [ +0.1,+3.3]$\\\midrule
\textbf{Mean}&&&$\mathbf{+0.9}\ [ +0.0,+1.9]$\\\bottomrule
\end{tabular*}\end{table}
The difference between the issued questions and the alternatives falls from 10.0 to 1.9 percentage points on news as we impose these restrictions. The corresponding differences fall from 7.7 to 2.7 points on MuSiQue and from 7.8 to 0.5 on 2Wiki. The increase in the control rate across all three collections indicates that knowing which relations apply to an entity accounts for much of the initial difference. We therefore use an applicable alternative to test whether the question prompted by the passage has additional predictive value.\quad \textbf{Test on new questions.}\enspace For the 8,366 new pairs, the mean of the three collection gaps is $+0.9$ \ci{0.0}{+1.9} points (\cref{tab:fresh}). The 95\% interval for 2Wiki lies above zero. The intervals for news and MuSiQue each include zero. The evidence for H1 is strongest on 2Wiki, where later facts answer 13.8\% of issued questions and 12.1\% of the alternatives.\quad \textbf{Previously unrecorded values.}\enspace Some accepted answers repeat the subject's name. Excluding these answers and facts that link a subject to itself raises the mean advantage to $+1.3$ \ci{+0.4}{+2.3} points and the news estimate to $+2.6$ \ci{+1.0}{+4.4}. An answer can also repeat a value already associated with the subject in an earlier passage. When we count only values previously unconnected to that subject, the mean advantage is $+1.9$ \ci{+1.2}{+2.7} points. This analysis measures how often a question anticipates a new association in the graph (\cref{app:controls}).

\begin{figure}[t]
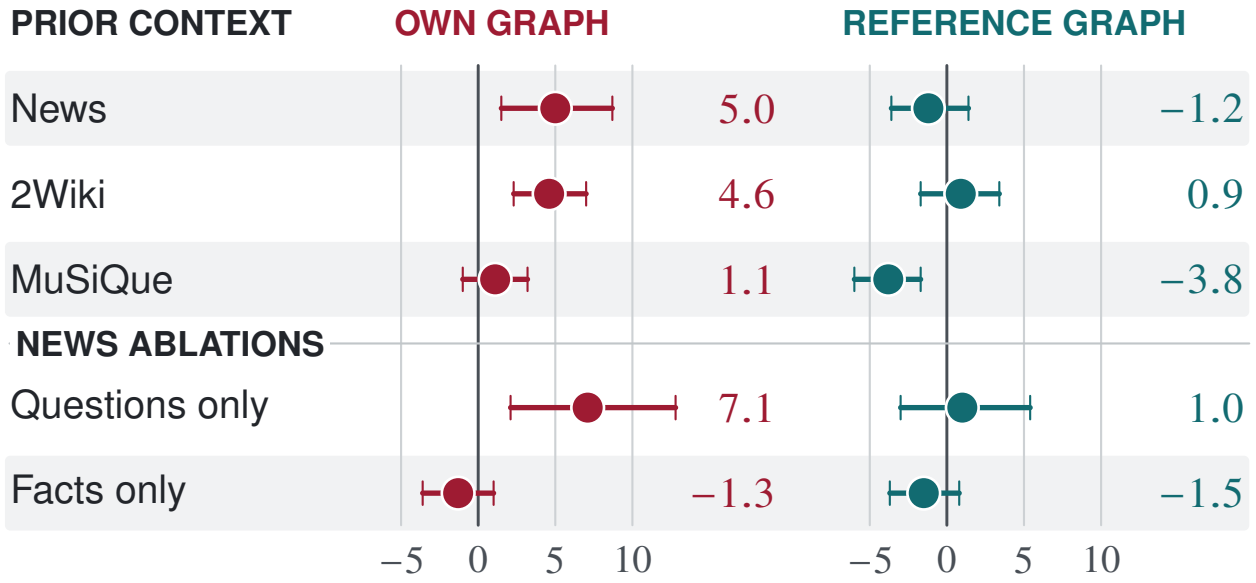
\centering\steerplot\par
\caption{\textbf{Change in the gap between issued and control questions.} Each row compares a reading policy with the reference policy. The top three rows supply both earlier facts and questions. The last two isolate each source on news. We score each policy on its own graph (left) or both on the reference graph (right). Bars are 95\% intervals in percentage points.}\label{fig:steer}\end{figure}
\begin{table}[t]\centering\smalltab
\caption{\textbf{Answer availability on news.} Each entry is a contribution to the matched gap in points for batches 1--8. Match counts fulfilled items the extractor also answered without documents. Other counts the remaining fulfilled items. Both contributions use all matched pairs as the denominator. Totals use unrounded rates.}\label{tab:scale}
\begin{tabular*}{\linewidth}{@{\extracolsep{\fill}}lrrr@{}}\toprule
\thd{Extractor}&\thd{Total}&\thd{Match}&\thd{Other}\\\midrule
Qwen3.5-9B&$-0.4$&$-0.6$&$+0.1$\\
DeepSeek-V4.1-Flash&$+2.9$&$+2.6$&$+0.4$\\
DeepSeek-V4-Pro&$+6.0$&$+5.0$&$+0.9$\\\bottomrule
\end{tabular*}\end{table}
\par\noindent\textbf{Prior knowledge of the answer.}\enspace A fact new to the graph may already be familiar to the extractor. We asked each extractor to answer fulfilled questions, including controls, without documents. To compare these results with RQ2, we exclude answers that repeat the subject or relate it to itself and restrict both analyses to batches 1--8. This changes the reference gap on news from 2.6 to 2.9 points. The two DeepSeek models have similar fulfillment rates for applicable alternatives, 8.1\% for Flash and 7.9\% for Pro. Their own questions receive answers at rates of 11.0\% and 13.8\%, respectively. Thus, the difference between the two gaps arises primarily from the fulfillment rates for the models' own questions. Of the Pro model's 6.0-point advantage, $+5.0$ \ci{+3.3}{+6.8} points come from answers it can also supply from the question alone. The remaining contribution is $+0.9$ \ci{-0.1}{+2.0} points. The corresponding contributions for Flash are $+2.6$ and $+0.4$ points (\cref{tab:scale}). For both models, most of the measured advantage comes from questions the model can answer independently. The contributions in \cref{eq:split} count both members of every pair, including questions that remain unresolved. \Cref{app:prior} reports the conditional rates among fulfilled questions.

\researchq{2}{RQ2. Prediction and evidence acquisition}
For H2, Flash reads the same documents with and without earlier facts and open questions. We first check each reading's predictions on its own graph. On news, the proportion of its questions answered by facts in its graph rises from 11.0\% to 17.0\%. The rate for matched alternatives rises from 8.1\% to 9.0\%. We compute the gap before rounding either rate. It rises from 2.9 to 7.9 points, a change of $+5.0$ \ci{+1.5}{+8.7} points (\cref{fig:steer}).\quad \textbf{Evaluation on the reference graph.}\enspace We then check both sets against the graph built without earlier facts or open questions. On this graph, the gap for questions generated with prior context is 1.7 points. Relative to the original 2.9-point advantage, the estimated change is $-1.2$ \ci{-3.6}{+1.4} points. These results suggest that prior context guides evidence acquisition by helping the model record relevant facts. With the evidence held fixed, we find no clear improvement in prediction.
\begin{table}[t]\centering\smalltab
\caption{\textbf{Accuracy on independently written questions.} Each column uses 1,000 questions and one reader. The first two Q-PAIR rows use the same facts with and without the question index. The last Q-PAIR row also supplies history during extraction.}\label{tab:qa}
\begin{tabular*}{\linewidth}{@{\extracolsep{\fill}}lrr@{}}\toprule
\thd{Evidence supplied to the reader}&\thd{MuSiQue}&\thd{2Wiki}\\\midrule
Question alone&39.3&68.1\\
Dense retrieval, five passages&63.2&86.2\\
Dense retrieval, ten passages&67.9&87.4\\\midrule
Directly extracted triples&60.7&87.1\\
Q-PAIR, facts only at retrieval&61.4&87.0\\
\hi{Q-PAIR, indexed}&\hi{64.3}&\hi{89.7}\\
Q-PAIR, indexed with history&65.4&89.6\\\midrule
Benchmark support passages&82.5&91.9\\\bottomrule
\end{tabular*}\end{table}
\begin{table*}[t]\centering\smalltab
\caption{\textbf{Accuracy gains from integrating evidence across views in Q-PAIR.} Separate searches expand within a view. Merged searches can also cross views. No join retains only initial matches. Points and bars give paired differences and 95\% intervals on a common scale from $-3$ to $+11$ percentage points. The graph connects the supporting passages for 367 MuSiQue and 495 2Wiki questions (Linked).}\label{tab:joins}
\begin{tabular*}{\linewidth}{@{\extracolsep{\fill}}llcrcr@{}}\toprule
\thd{Retrieval comparison}&\thd{Sample}&\multicolumn{2}{c}{\textcolor{Indigo}{\textbf{MuSiQue}}}&\multicolumn{2}{c}{\textcolor{Sea}{\textbf{2Wiki}}}\\\cmidrule(lr){3-4}\cmidrule(l){5-6}
Merged $-$ separate views & All &\viewci{Indigo}{-.8}{1.1}{2.9}& $+1.1\ [-0.8,+2.9]$ &\viewci{Sea}{1.1}{2.6}{4.1}& $+2.6\ [+1.1,+4.1]$\\
\textbf{Merged $-$ separate views} & \textbf{Linked} &\viewci{Indigo}{1.6}{4.6}{7.8}& $\mathbf{+4.6}\ [+1.6,+7.8]$ &\viewci{Sea}{1.1}{3.6}{6.1}& $\mathbf{+3.6}\ [+1.1,+6.1]$\\
Merged $-$ no join & All &\viewci{Indigo}{-.8}{1.1}{3.0}& $+1.1\ [-0.8,+3.0]$ &\viewci{Sea}{2.6}{4.3}{6.0}& $+4.3\ [+2.6,+6.0]$\\
Merged $-$ no join & Linked &\viewci{Indigo}{.9}{4.1}{7.2}& $+4.1\ [+0.9,+7.2]$ &\viewci{Sea}{4.6}{7.5}{10.4}& $+7.5\ [+4.6,+10.4]$\\\midrule
Merged $-$ no join under a plan & All &\viewci{Indigo}{-.9}{.9}{2.7}& $+0.9\ [-0.9,+2.7]$ &\viewci{Sea}{-2}{-.8}{.4}& $-0.8\ [-2.0,+0.4]$\\
Add offline paths to merged & All &\viewci{Indigo}{-2.2}{-.7}{.8}& $-0.7\ [-2.2,+0.8]$ &\viewci{Sea}{-.9}{0}{1}& $0.0\ [-0.9,+1.0]$\\\bottomrule
\end{tabular*}\end{table*}
\par\noindent\textbf{Separate effects of earlier questions and facts.}\enspace Giving the model earlier questions alone increases the advantage by $+7.1$ \ci{+2.1}{+12.8} points on its own news graph. Giving it earlier facts alone changes the advantage by $-1.3$ \ci{-3.6}{+1.0} points. The direct difference is $+8.4$ \ci{+3.3}{+14.4} points. We also inspected the prompts used when the answering facts were recorded. With full history, 76\% of fulfilled questions appeared in the prompt for the passage that supplied their answer. With questions alone, the proportion was 78\%. The model thus frequently had access to the specific information request when it encountered the answering passage.\quad \textbf{Variation across collections.}\enspace On 2Wiki, supplying prior facts and questions increases the advantage by 4.6 points on the model's own graph and 0.9 points on the reference graph. The corresponding changes on MuSiQue are $+1.1$ and $-3.8$ points. The intervals in \cref{fig:steer} support H2 on news and 2Wiki. The news comparison between questions and facts is more pronounced than the corresponding comparison on 2Wiki (\cref{tab:policies}).

\researchq{3}{RQ3. Retrieval through answered questions}
We first examine the overlap between the model's open questions and independently written multi-hop questions. The model had already asked about at least one supporting fact for 9.7\% of MuSiQue questions and 8.7\% of 2Wiki questions (\cref{tab:overlap}). For H3, we test whether indexing facts by the questions they answer improves accuracy on these benchmarks. We hold the reference graph and cross-view joins fixed. Accuracy rises from 61.4\% to 64.3\% on MuSiQue and from 87.0\% to 89.7\% on 2Wiki (\cref{tab:qa}). The paired gains of $+2.9$ \ci{+0.8}{+5.1} and $+2.7$ \ci{+1.2}{+4.2} points support H3 on both benchmarks.\quad \textbf{Separating the index from graph construction.}\enspace Relative to a graph built by direct triple extraction, the indexed system gains $+3.6$ \ci{+1.1}{+6.0} points on MuSiQue and $+2.6$ \ci{+1.0}{+4.4} on 2Wiki. Without the question index, the two graphs differ by 0.7 and $-0.1$ points, respectively. The paired comparisons in \cref{tab:accessci} therefore locate most of the observed advantage in the additional route to the same facts. Providing prior facts and open questions during construction changes indexed accuracy by $+1.1$ \ci{-0.9}{+3.1} points on MuSiQue and $-0.1$ \ci{-1.3}{+1.2} on 2Wiki.
\enspace\textbf{Comparison with dense retrieval.}\enspace With five source passages, the advantage of indexed Q-PAIR over dense retrieval is $+1.1$ \ci{-1.4}{+3.6} points on MuSiQue and $+3.5$ \ci{+1.6}{+5.4} on 2Wiki. Increasing the dense retrieval budget to ten passages raises its accuracy to 67.9\% and 87.4\%. The larger passage set yields the higher accuracy on MuSiQue. On 2Wiki the graph retains a $+2.3$ \ci{+0.5}{+4.1} point advantage. Both five-passage procedures limit the number of sources equally, although the graph reader also receives up to 25 triples.

\researchq{4}{RQ4. Evidence integration across views}
To isolate the effect of cross-view joins, we keep the index and initial matches fixed and vary whether the search can follow shared entities across views. Among pairs of facts that share an entity across two passages, 61\% belong to different views on MuSiQue and 35\% on 2Wiki. These percentages describe the full graph. H4 concerns the connections among the passages supporting each individual answer.\quad \textbf{All benchmark questions.}\enspace Compared with searching separately within each view, allowing joins across views increases accuracy by 1.1 points on MuSiQue and 2.6 points on 2Wiki (\cref{tab:joins}). The 95\% interval lies above zero on 2Wiki and spans zero on MuSiQue. To examine what reaches the reader, we measure how often it receives every annotated supporting passage. This proportion rises from 38.1\% to 41.9\% on MuSiQue and from 64.8\% to 80.5\% on 2Wiki (\cref{tab:mergesupp}). The collection with the smaller proportion of cross-view pairs thus shows the larger improvement in recovering the evidence required by users.\quad \textbf{Questions with connected evidence.}\enspace The graph connects all supporting passages for 367 of 1,000 MuSiQue questions and 495 of 1,000 2Wiki questions. Within these subsets, joining views increases accuracy from 70.0\% to 74.7\% and from 81.6\% to 85.3\%, respectively. Computing the paired differences before rounding the accuracies gives gains of 4.6 and 3.6 points. Both intervals exclude zero, supporting H4. The gain on linked questions exceeds that on the remaining questions by $+5.6$ \ci{+1.7}{+9.5} points on MuSiQue and $+2.1$ \ci{-1.0}{+5.0} on 2Wiki. The direct comparison establishes a difference between subgroups on MuSiQue. On 2Wiki the estimates are compatible with benefits in both groups.
\enspace\textbf{Amount of evidence.}\enspace Merged and separate searches return comparable amounts of evidence. We also compare merging with a procedure that fills the 25 fact positions with the next most similar facts without expanding through shared entities. Among linked questions, the estimated gains are $+3.0$ \ci{0.0}{+6.1} points on MuSiQue and $+7.7$ \ci{+4.7}{+10.7} on 2Wiki. The latter result indicates that the choice of facts contributes to the gain even when the search can fill the available space by similarity alone.
\enspace\textbf{Alternative ways of integrating evidence.}\enspace For sequential retrieval the baseline uses only the initial matches at each step. Adding expansion both within and across views changes accuracy by $+0.9$ points on MuSiQue and $-0.8$ on 2Wiki. Both intervals include zero (\cref{tab:joins}). This comparison measures the total contribution of expansion under a plan. Adding a precomputed index of pairs of facts to the merged graph changes accuracy by $-0.7$ and $0.0$ points. On 2Wiki this index improves complete support retrieval from 80.5\% to 85.8\%, yet both procedures answer 89.7\% correctly. The improvement in retrieval coverage therefore occurs without an accompanying increase in answer accuracy (\cref{fig:coverage}).

\begin{figure}[t]
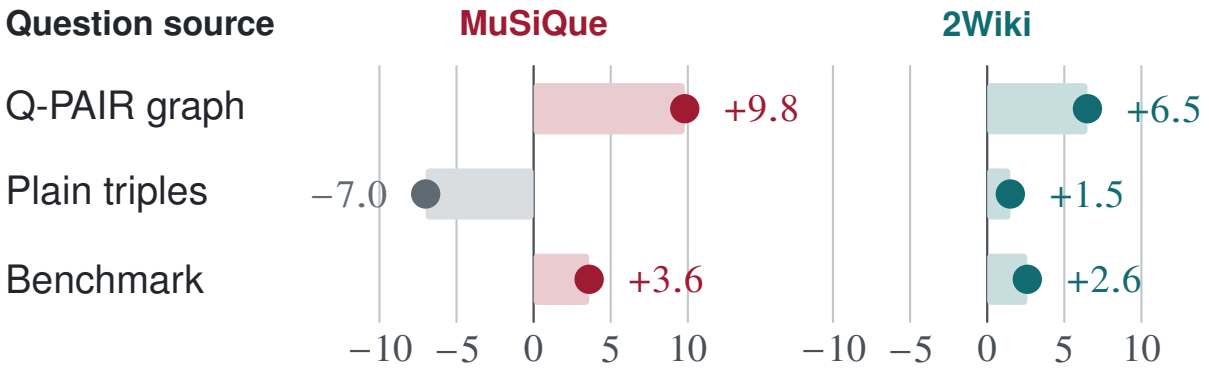
\centering\rankplot\par
\caption{\textbf{Relative accuracy by source of evaluation questions.} Each value is the difference in accuracy between Q-PAIR with the question index and the system that uses directly extracted triples, in percentage points. Positive values favor Q-PAIR. The rows change the source of the test questions while retaining the same two answering systems.}\label{fig:rank}\end{figure}
\researchq{5}{RQ5. Selection using generated questions}
We generate multi-hop test questions from paths in a completed graph. Other graphs of the same documents may lack facts on those paths. To test H5, we vary which graph supplies the paths while evaluating the same retrieval systems on each set of questions.\quad \textbf{Ranking two fixed systems.}\enspace On 600 questions generated from the indexed Q-PAIR graph for MuSiQue, the reader answers 94.8\% correctly using that graph and 85.0\% using directly extracted triples. The difference is $+9.8$ \ci{+7.0}{+12.7} points. On 200 questions generated from directly extracted triples, the same systems score 85.5\% and 92.5\%. The difference becomes $-7.0$ \ci{-12.0}{-2.5} points (\cref{fig:rank}). Changing the generating graph shifts the estimated advantage by 16.8 points and reverses the ranking. The independent benchmark favors indexed Q-PAIR by 3.6 points. On 2Wiki the corresponding differences are $+6.5$, $+1.5$, and $+2.6$ points. The direction is consistent across all three populations on this benchmark.\quad \textbf{Decisions across ten systems.}\enspace The Spearman correlation between rankings on questions generated from the indexed graph and on benchmark questions is $0.14$ \ci{-0.10}{+0.37} on MuSiQue and $0.78$ \ci{0.61}{0.92} on 2Wiki. Using the interval rule in \cref{sec:self}, the two question sets yield the same decision in two of eight comparisons on MuSiQue and seven of eight on 2Wiki (\cref{fig:decisionmap}). Six discrepancies involve an unresolved comparison. The remaining case favors opposite choices. On MuSiQue, adding a plan that automatically retrieves facts about earlier answers changes accuracy by $-3.2$ points on generated questions and $+4.2$ on benchmark questions. The ranking meets the planned correlation threshold of 0.7 on 2Wiki. The nine agreements and one opposing choice across 16 comparisons place the combined result below the planned decision criterion.

\section{Discussion}\label{sec:discussion}
\paragraph{Prediction and evidence acquisition.}
An open question predicts what a later passage may reveal and guides evidence acquisition by identifying a gap in the agent's knowledge. In the news experiment, access to earlier questions and facts increases the matched gap by 5.0 points on the graph that the model constructs. When the same predictions are evaluated on the reference graph, the estimated change is $-1.2$ points. The first comparison measures how often the agent resolves its own questions relative to plausible alternatives. The second tests whether prior context helps the agent predict which facts a model will record without that guidance. The larger effect of prior questions than of prior facts on news (\cref{fig:steer}) supports the interpretation that specifying the missing information helps the agent acquire it.
\par\noindent\textbf{Evidence integration across views.}\enspace A fact can answer more than one question. In \cref{fig:opening}, the model's question identifies Vale by name, whereas the user identifies her by a book. A cross-view join follows Vale from the authorship fact in one view to the birthplace fact in another. A sequence of queries can achieve a similar result by substituting the author's name into a subsequent query. This provides one explanation for the smaller estimated contribution of graph expansion under a plan. The comparison under a plan measures the effect of all expansion at each step. The single-search comparison between merged and separate views isolates expansion across views. A direct comparison with a single search would also reflect differences in the number of retrieval and generation calls.
\par\noindent\textbf{Independent evaluation.}\enspace Questions generated from a graph test the ability to use paths already present in that graph. Independent questions also test whether the necessary relations are represented. For example, without the question index, the reader answers 94.0\% of questions generated from the MuSiQue graph and 61.4\% of benchmark questions correctly (\cref{tab:sysfull}). Adding the index improves these rates by 0.8 and 2.9 points, respectively. The reversal in \cref{fig:rank} shows that the choice of generating graph can change which retrieval system an agent would select.

\section{Limitations}\label{sec:limits}
For entities that recur in the graph, we assess how well the model predicts which properties later passages will reveal. Evaluating all open questions would also test whether the model can predict which entities will recur. Independent readers could identify which questions the source passages answer. We could then trace missed answers to extraction, entity matching, retrieval or verification. For example, the graph may contain an answer outside the 30 facts the checker examines. Our intervals quantify sampling uncertainty for the observed graphs and their 12 views. We used publication order for news and one random order for Wikipedia. Varying the passage order and the way we group relations into views would test the robustness of our findings.

\section{Conclusion}\label{sec:conclusion}
In Q-PAIR, a model asks open questions to predict what later passages will reveal. Our news experiment suggests that these questions help the model recognize and record facts that fill gaps in its knowledge. To make each fact easier to retrieve, Q-PAIR indexes it by the questions it answers. This approach improved accuracy on both multi-hop benchmarks. When the supporting passages shared an entity, following that entity across graph views yielded more accurate answers than searching each view separately. Together, these findings show how a symbolic world model can use its own questions to guide learning and combine evidence across documents to answer questions posed by users.

\begingroup
\titleformat{\section}[runin]{\large\bfseries\color{Ink}}{}{0pt}{}
\section*{Acknowledgements.}\label{sec:acknowledgements} This research was supported by the MIND Lab at the University of Alabama. Any opinions, findings, conclusions, or recommendations expressed in this material are those of the authors and do not necessarily reflect the views of the MIND Lab or the University of Alabama.\par
\endgroup

\endgroup
\clearpage
\begingroup\linespread{1.0}\normalsize\selectfont
\setlength{\bibsep}{5pt plus 2pt minus 2pt}
\bibliographystyle{unsrtnat}
\bibliography{references}

\begin{thebibliography}{25}
\providecommand{\natexlab}[1]{#1}
\providecommand{\url}[1]{\texttt{#1}}
\expandafter\ifx\csname urlstyle\endcsname\relax
  \providecommand{\doi}[1]{doi: #1}\else
  \providecommand{\doi}{doi: \begingroup \urlstyle{rm}\Url}\fi

\bibitem[Ha and Schmidhuber(2018)]{ha}
David Ha and Jürgen Schmidhuber.
\newblock {\href{https://arxiv.org/abs/1803.10122}{World models}}.
\newblock \emph{arXiv:1803.10122}, 2018.

\bibitem[Hafner et~al.(2023)Hafner, Pasukonis, Ba, and Lillicrap]{dream}
Danijar Hafner, Jurgis Pasukonis, Jimmy Ba, and Timothy Lillicrap.
\newblock {\href{https://arxiv.org/abs/2301.04104}{Mastering diverse domains
  through world models}}.
\newblock \emph{arXiv:2301.04104}, 2023.

\bibitem[Lin et~al.(2024)Lin, Du, Watkins, Hafner, Abbeel, Klein, and
  Dragan]{dynalang}
Jessy Lin, Yuqing Du, Olivia Watkins, Danijar Hafner, Pieter Abbeel, Dan Klein,
  and Anca Dragan.
\newblock {\href{https://proceedings.mlr.press/v235/lin24g.html}{Learning to
  model the world with language}}.
\newblock In \emph{ICML}, 2024.

\bibitem[Vafa et~al.(2024)Vafa, Chen, Rambachan, Kleinberg, and
  Mullainathan]{vafa}
Keyon Vafa, Justin~Y. Chen, Ashesh Rambachan, Jon Kleinberg, and Sendhil
  Mullainathan.
\newblock {\href{https://openreview.net/forum?id=aVK4JFpegy}{Evaluating the
  world model implicit in a generative model}}.
\newblock In \emph{NeurIPS}, 2024.

\bibitem[Ammanabrolu and Riedl(2021)]{text}
Prithviraj Ammanabrolu and Mark Riedl.
\newblock
  {\href{https://proceedings.neurips.cc/paper/2021/hash/1e747ddbea997a1b933aaf58a7953c3c-Abstract.html}{Learning
  knowledge graph-based world models of textual environments}}.
\newblock In \emph{NeurIPS}, 2021.

\bibitem[Anokhin et~al.(2025)Anokhin, Semenov, Sorokin, Evseev, Kravchenko,
  Burtsev, and Burnaev]{ari}
Petr Anokhin, Nikita Semenov, Artyom Sorokin, Dmitry Evseev, Andrey Kravchenko,
  Mikhail Burtsev, and Evgeny Burnaev.
\newblock {\href{https://doi.org/10.24963/ijcai.2025/2}{AriGraph: Learning
  knowledge graph world models with episodic memory for LLM agents}}.
\newblock In \emph{IJCAI}, 2025.

\bibitem[Wu et~al.(2024)Wu, Mangla, Dimakis, Durrett, and Li]{wu}
Yating Wu, Ritika Mangla, Alexandros~G. Dimakis, Greg Durrett, and Junyi~Jessy
  Li.
\newblock {\href{https://doi.org/10.18653/v1/2024.emnlp-main.1114}{Which
  questions should I answer? Salience prediction of inquisitive questions}}.
\newblock In \emph{EMNLP}, 2024.

\bibitem[Nogueira et~al.(2019)Nogueira, Yang, Lin, and Cho]{nog}
Rodrigo Nogueira, Wei Yang, Jimmy Lin, and Kyunghyun Cho.
\newblock {\href{https://arxiv.org/abs/1904.08375}{Document expansion by query
  prediction}}.
\newblock \emph{arXiv:1904.08375}, 2019.

\bibitem[Lewis et~al.(2021)Lewis, Wu, Liu, Minervini, Küttler, Piktus,
  Stenetorp, and Riedel]{paq}
Patrick Lewis, Yuxiang Wu, Linqing Liu, Pasquale Minervini, Heinrich Küttler,
  Aleksandra Piktus, Pontus Stenetorp, and Sebastian Riedel.
\newblock {\href{https://doi.org/10.1162/tacl_a_00415}{PAQ: 65 million
  probably-asked questions and what you can do with them}}.
\newblock \emph{Transactions of the Association for Computational Linguistics},
  2021.

\bibitem[Liu et~al.(2025)Liu, Wang, Chen, Li, Xiong, Yu, and Zhang]{hop}
Hao Liu, Zhengren Wang, Xi~Chen, Zhiyu Li, Feiyu Xiong, Qinhan Yu, and Wentao
  Zhang.
\newblock {\href{https://doi.org/10.18653/v1/2025.findings-acl.97}{HopRAG:
  Multi-hop reasoning for logic-aware retrieval-augmented generation}}.
\newblock In \emph{Findings of ACL}, 2025.

\bibitem[Trivedi et~al.(2022)Trivedi, Balasubramanian, Khot, and Sabharwal]{mu}
Harsh Trivedi, Niranjan Balasubramanian, Tushar Khot, and Ashish Sabharwal.
\newblock {\href{https://doi.org/10.1162/tacl_a_00475}{MuSiQue: Multihop
  questions via single-hop question composition}}.
\newblock \emph{Transactions of the Association for Computational Linguistics},
  2022.

\bibitem[Ho et~al.(2020)Ho, Nguyen, Sugawara, and Aizawa]{wiki}
Xanh Ho, Anh-Khoa~Duong Nguyen, Saku Sugawara, and Akiko Aizawa.
\newblock {\href{https://doi.org/10.18653/v1/2020.coling-main.580}{Constructing
  a multi-hop QA dataset for comprehensive evaluation of reasoning steps}}.
\newblock In \emph{COLING}, 2020.

\bibitem[Chattopadhyay et~al.(2025)Chattopadhyay, Dandekar, and Roy]{mgs}
Aniruddha Chattopadhyay, Raj Dandekar, and Kaushik Roy.
\newblock {\href{https://arxiv.org/abs/2507.09854}{Learning and reasoning with
  model-grounded symbolic artificial intelligence systems}}.
\newblock In \emph{NeSy}, 2025.

\bibitem[Halawi et~al.(2024)Halawi, Zhang, Chen, and Steinhardt]{forecast}
Danny Halawi, Fred Zhang, Yueh-Han Chen, and Jacob Steinhardt.
\newblock {\href{https://openreview.net/forum?id=FlcdW7NPRY}{Approaching
  human-level forecasting with language models}}.
\newblock In \emph{NeurIPS}, 2024.

\bibitem[Liška et~al.(2022)]{stream}
Adam Liška et~al.
\newblock {\href{https://proceedings.mlr.press/v162/liska22a.html}{StreamingQA:
  A benchmark for adaptation to new knowledge over time in question answering
  models}}.
\newblock In \emph{ICML}, 2022.

\bibitem[Golchin and Surdeanu(2024)]{time}
Shahriar Golchin and Mihai Surdeanu.
\newblock {\href{https://openreview.net/forum?id=2Rwq6c3tvr}{Time travel in
  LLMs: Tracing data contamination in large language models}}.
\newblock In \emph{ICLR}, 2024.

\bibitem[Lewis et~al.(2020)Lewis, Perez, Piktus, Petroni, Karpukhin, Goyal,
  K{\"u}ttler, Lewis, tau Yih, Rockt{\"a}schel, Riedel, and Kiela]{rag}
Patrick Lewis, Ethan Perez, Aleksandra Piktus, Fabio Petroni, Vladimir
  Karpukhin, Naman Goyal, Heinrich K{\"u}ttler, Mike Lewis, Wen tau Yih, Tim
  Rockt{\"a}schel, Sebastian Riedel, and Douwe Kiela.
\newblock
  {\href{https://proceedings.neurips.cc/paper/2020/hash/6b493230-Abstract.html}{Retrieval-augmented
  generation for knowledge-intensive NLP tasks}}.
\newblock In \emph{NeurIPS}, 2020.

\bibitem[Jiménez~Gutiérrez et~al.(2024)Jiménez~Gutiérrez, Shu, Gu,
  Yasunaga, and Su]{hip}
Bernal Jiménez~Gutiérrez, Yiheng Shu, Yu~Gu, Michihiro Yasunaga, and Yu~Su.
\newblock {\href{https://openreview.net/forum?id=hkujvAPVsg}{HippoRAG:
  Neurobiologically inspired long-term memory for large language models}}.
\newblock In \emph{NeurIPS}, 2024.

\bibitem[Jiménez~Gutiérrez et~al.(2025)Jiménez~Gutiérrez, Shu, Qi, Zhou,
  and Su]{hip2}
Bernal Jiménez~Gutiérrez, Yiheng Shu, Weijian Qi, Sizhe Zhou, and Yu~Su.
\newblock {\href{https://openreview.net/forum?id=LWH8yn4HS2}{From RAG to
  memory: Non-parametric continual learning for large language models}}.
\newblock In \emph{ICML}, 2025.

\bibitem[Zhang and Soh(2024)]{edc}
Bowen Zhang and Harold Soh.
\newblock {\href{https://doi.org/10.18653/v1/2024.emnlp-main.548}{Extract,
  define, canonicalize: An LLM-based framework for knowledge graph
  construction}}.
\newblock In \emph{EMNLP}, 2024.

\bibitem[Trivedi et~al.(2023)Trivedi, Balasubramanian, Khot, and
  Sabharwal]{ircot}
Harsh Trivedi, Niranjan Balasubramanian, Tushar Khot, and Ashish Sabharwal.
\newblock {\href{https://aclanthology.org/2023.acl-long.557/}{Interleaving
  retrieval with chain-of-thought reasoning for knowledge-intensive multi-step
  questions}}.
\newblock In \emph{ACL}, 2023.

\bibitem[Asai et~al.(2024)Asai, Wu, Wang, Sil, and Hajishirzi]{selfrag}
Akari Asai, Zeqiu Wu, Yizhong Wang, Avirup Sil, and Hannaneh Hajishirzi.
\newblock {\href{https://openreview.net/forum?id=hSyW5go0v8}{Self-RAG: Learning
  to retrieve, generate, and critique through self-reflection}}.
\newblock In \emph{ICLR}, 2024.

\bibitem[Li et~al.(2025)Li, Chen, Yu, Lin, Lu, Tang, Huang, Han, Sun, and
  Li]{struct}
Zhuoqun Li, Xuanang Chen, Haiyang Yu, Hongyu Lin, Yaojie Lu, Qiaoyu Tang, Fei
  Huang, Xianpei Han, Le~Sun, and Yongbin Li.
\newblock {\href{https://openreview.net/forum?id=GhexuBLxbO}{StructRAG:
  Boosting knowledge intensive reasoning of LLMs via inference-time hybrid
  information structurization}}.
\newblock In \emph{ICLR}, 2025.

\bibitem[Gong et~al.(2025)Gong, Stankevičiūtė, Wan, Kabra, Thesmar, Lee,
  Klenke, Gomes, and Weinberger]{phantom}
Albert Gong, Kamilė Stankevičiūtė, Chao Wan, Anmol Kabra, Raphael Thesmar,
  Johann Lee, Julius Klenke, Carla~P. Gomes, and Kilian~Q. Weinberger.
\newblock {\href{https://openreview.net/forum?id=DIZItj8ueN}{PhantomWiki:
  On-demand datasets for reasoning and retrieval evaluation}}.
\newblock In \emph{ICML}, 2025.

\bibitem[Tang and Yang(2024)]{news}
Yixuan Tang and Yi~Yang.
\newblock {\href{https://openreview.net/forum?id=t4eB3zYWBK}{MultiHop-RAG:
  Benchmarking retrieval-augmented generation for multi-hop queries}}.
\newblock In \emph{COLM}, 2024.

\end{thebibliography}
\endgroup
\clearpage
\onecolumn
\appendix
\linespread{1.04}\selectfont
\setlength{\parskip}{1.5pt}
\setlength{\parindent}{1em}
\newtcolorbox{qprompt}{enhanced,sharp corners,frame hidden,colback=Mist,borderline west={1.5pt}{0pt}{Teal},boxsep=0pt,left=7pt,right=7pt,top=4pt,bottom=4pt,before skip=4pt,after skip=5pt,fontupper=\small}
\newcommand{\est}[3]{$#1\,[#2,#3]$}
\newcommand{\apstart}{\clearpage}
\renewcommand{\thetable}{\thesection.\arabic{table}}
\renewcommand{\thefigure}{\thesection.\arabic{figure}}
\setcounter{table}{0}\setcounter{figure}{0}
\renewcommand{\theHtable}{supp.\thesection.\arabic{table}}
\renewcommand{\theHfigure}{supp.\thesection.\arabic{figure}}
\renewcommand{\theequation}{\thesection.\arabic{equation}}
\renewcommand{\theHequation}{app.\thesection.\arabic{equation}}\setcounter{equation}{0}
\section{Extraction prompts and construction of the symbolic state in Q-PAIR}
\label{app:prompts}

\paragraph{Reading without prior questions.} The language model receives one passage and the names of relations used in earlier batches. We instruct the model to write both questions it can answer from the passage and questions it cannot yet answer. The following excerpts reproduce the instructions. Braces mark input fields, and the response schema is abbreviated. The term \emph{memory} in the original prompts denotes facts and questions retrieved from preceding batches.

\begin{qprompt}
You keep a knowledge graph of a growing document collection. A new passage arrived. Do these steps in this
order.

Step 1. Infer questions. Write the questions that a user can ask and that this passage answers (at most 6).
Cover each important named entity. Then write the questions that this passage raises but does not answer (at
most 3). These are facts about its entities that a later document can give, for example the birthplace of a
person who is named but not described.

Step 2. Schema. For each question, name the relation that it asks about. Use a short, generic, reusable
relation name in snake\_case (examples: directed\_by, born\_in, located\_in, member\_of,
founded\_in\_year). Use a relation from the list of known relations when one fits. Give the type of the
subject and of the object (examples: person, film, city, country, organization, date, number).

Step 3. Bind facts. For each answered question, give the triple(s) from the passage that answer it. For each
unanswered question, give an open triple with object null. \{title rule\} Replace pronouns with the entity
name.

Known relations: \{relations\}\quad Passage title: \{title\}\quad Passage: \{text\}

Return only a JSON object with this form: \{``questions'': [\{``q'', ``answered'': true, ``answer'',
``triples'': [\{``s'', ``s\_type'', ``r'', ``o'', ``o\_type''\}]\}, \{``q'', ``answered'': false,
``triples'': [\{``s'', ``s\_type'', ``r'', ``o'': null, ``o\_type''\}]\}]\}
\end{qprompt}

\paragraph{Reading with prior facts and questions.} We insert the following instructions before the predicate list.

\begin{qprompt}
Memory. The graph holds these items from earlier passages (only the most related items are shown).
Known facts: \{20 facts\}
Open questions (no passage answered them yet): \{8 open questions\}
Use the memory in Step 1. If this passage answers an open question of the memory, write it as an answered
question. Do not write an open question that a known fact answers. Do not repeat an open question of the
memory. Write the open questions that are still not answered after you read the memory and this passage
together.
\end{qprompt}

The \emph{questions only} ablation removes the known facts and the sentence about them. The \emph{facts
only} ablation removes the open questions and the two sentences about them.

\par\noindent\textbf{Examples (history and examples setting).}\par
\begin{qprompt}
Users of this collection asked questions like these examples (with their answers). The examples are not about
this passage. They show which kinds of facts users need. When the passage allows it, write questions
(answered and open) that ask for the same kinds of facts. Each of your questions asks for one fact.
\{8 question-answer pairs\}
\end{qprompt}
The pairs come from a held-out pool. A pool question is dropped when it shares a gold passage, a
sub-question or an evidence triple with a test question. Pool sizes: 23 (MuSiQue), 82 (2Wiki), 100 (news).

\par\noindent\textbf{Fulfillment checker.}\par
\begin{qprompt}
Facts from a knowledge graph: \{30 numbered facts\}\quad Question: \{question\}

Does one of the facts give the answer to the question? The fact must be about the same entity and must give
the specific value that the question asks for. A related fact that does not give that value is not an
answer. Return only a JSON object: \{``answered'': true or false, ``fact'': the number of the fact or null,
``answer'': short answer or empty\}
\end{qprompt}

\par\noindent\textbf{Applicability check.}\par
\begin{qprompt}
Entity: \{entity\}\quad Question: \{question\}

Can a person ask this question about this entity, so that a true answer can exist? For example, a city has
no birth date, a film has no spouse, and a person has no population. You do not need to know the answer.
Reply with one word: yes or no.
\end{qprompt}
For each open question we draw up to eight candidate control questions of the same entity type with a
different relation name and a different entity. We retain the first candidate the applicability check accepts. This yields a comparison for 97\% to 99\% of the open questions.

\paragraph{Source conventions.} For Wikipedia, the extractor names the main entity using the passage title with parenthetical qualifiers removed. Other entities retain the full name used in the passage. For news, the title contains a headline, source, and publication date. The extractor uses full names and resolves relative dates against the article date. These rules apply to every graph construction policy for the corresponding corpus.

\clearpage\subsection{How a passage changes the representation}
The batch in which the model generates a question determines which facts qualify as subsequent evidence. A later answer therefore adds an observation to the graph while leaving the original question associated with the passage that prompted it. We illustrate this convention with the example in \cref{fig:opening}. All three passages below are synthetic. The examples in \cref{tab:examples} come from the news collection.

\begin{qprompt}
\textbf{Batch 2.} The novel North Harbor was written by Mira Vale.\\[3pt]
\textbf{Batch 5.} Mira Vale was born in Linton and studied in Eastport.\\[3pt]
\textbf{Batch 7.} The town of Linton is in Arden.
\end{qprompt}
In batch 2 the model indexes the authorship fact by the question it answers. The open question about Vale's birthplace predicts that a later passage will name the city. In batch 5 this question can guide evidence acquisition by prompting the extractor to record the birthplace. The original prediction remains in the question log.

\par\smallskip\begingroup\centering\smalltab\renewcommand{\arraystretch}{1.10}
\captionsetup{hypcap=false}\captionof{table}{\textbf{Illustrative extraction records.} The two entries in batch 2 serve different purposes. Only the first supplies an observed fact. The later entries show how multiple candidate values can be associated with the same entity.}\label{tab:illustrate}
\begin{tabular*}{\linewidth}{@{\extracolsep{\fill}}clll@{}}\toprule
\thd{Batch}&\thd{Record}&\thd{Question}&\thd{Relational content}\\\midrule
2 & Answered & Who wrote North Harbor? & (North Harbor, authored by, Mira Vale)\\
2 & Open & Where was Mira Vale born? & (Mira Vale, born in, $?$)\\
5 & Answered & Where was Mira Vale born? & (Mira Vale, born in, Linton)\\
5 & Answered & Where did Mira Vale study? & (Mira Vale, studied in, Eastport)\\
7 & Answered & Where is Linton located? & (Linton, located in, Arden)\\\bottomrule\end{tabular*}\par\endgroup\smallskip

\paragraph{Verifying a prediction against recorded facts.}
Both facts about Mira Vale in batch 5 qualify for the evidence pool of the open question in \cref{tab:illustrate}. The checker must distinguish the birthplace from the place of study. A response of Linton can be supported by the first fact in batch 5. A response of Eastport would identify an entity of the appropriate type but would answer a different question. If the extractor retains only the education fact, the subject still recurs and the question remains eligible. The recorded outcome is then zero even though the passage explicitly gives the birthplace.

\paragraph{Integrating evidence across views to answer a user question.}
Consider the query \emph{Where was the author of North Harbor born?} The query contains the title and omits the author's name. The retriever can match the query to the answered question from batch 2, which points to the authorship fact. If the authorship and birthplace facts occupy different views, a separate search cannot reach the birthplace from this match. A cross-view join can follow Vale from the authorship fact to both biographical facts in batch 5. Either search could also retrieve the birthplace directly. The retrieval scores determine which facts fit within the evidence budget. The location fact in batch 7 is a further step away from the authorship fact. A single expansion from the authorship seed cannot reach it through Linton unless another seed provides the intervening connection.

\subsection{Information flow within a batch}
\begin{algorithmic}[1]
\Require Ordered batches $D_0,\ldots,D_{T-1}$ and extraction policy $h$
\State Initialize an empty graph, relation counts, question indexes, and occurrence records.
\For{$t=0,\ldots,T-1$}
\State Freeze the preceding state and select its 80 most frequent relation names, or all if fewer exist.
\ForAll{passages $p\in D_t$ independently}
\State Retrieve the context permitted by $h$ using the frozen state and the embedding of $p$.
\State Generate questions, relation names, types, and bindings from the passage in one call.
\State Retain the structured response with the passage identifier and batch number.
\EndFor
\State Add the observed triples and their sources, retaining occurrences supported by different passages.
\State Index facts by the questions they answer and log open questions at time $t$.
\State Refresh the relation counts and make the updated state available for the next batch.
\EndFor
\end{algorithmic}
\paragraph{Boundary cases.} The initial batch has an empty history under all policies. A fact extracted from a different passage in the same batch cannot fulfill a question issued in that batch. The final batch can supply evidence for all earlier batches but offers no remaining horizon for questions first issued there. These conventions apply to both the chronological and randomly ordered collections.

\clearpage\section{Data, inference settings, and retrieval baselines}\label{app:config}\setcounter{table}{0}\setcounter{figure}{0}\setcounter{equation}{0}
\subsection{Inference configuration and quality checks}
Graph construction, question answering, and evaluation require different inputs. \Cref{tab:models} identifies the model used for each role. We used OpenRouter and cached identical requests so that retrieval systems could share question decompositions. Before measuring fulfillment, we screened the two comparison models for their ability to produce valid JSON. Each succeeded on eight of eight passages. Invalid responses during extraction triggered up to two retries. On news, at most two of 4,574 passages failed for Qwen3.5-9B. DeepSeek-V4-Pro returned valid records for every passage.
\par\smallskip\begingroup\centering\smalltab\renewcommand{\arraystretch}{1.10}
\captionsetup{hypcap=false}\captionof{table}{\textbf{Model identifiers and settings.} The primary extractor also writes questions for the internal tests.}\label{tab:models}
\begin{tabular*}{\linewidth}{@{\extracolsep{\fill}}lll@{}}
\toprule
\thd{Role} & \thd{Model identifier} & \thd{Settings} \\
\midrule
Primary extractor & \texttt{deepseek/deepseek-v4.1-flash} & JSON, reasoning off, 4,000 tokens maximum \\
Comparison & \texttt{qwen/qwen3.5-9b} & Same as primary extractor \\
Comparison & \texttt{deepseek/deepseek-v4-pro} & Same as primary extractor \\
Reader & \texttt{openai/gpt-6-luna} & reasoning effort low \\
Judge and checker & \texttt{anthropic/claude-haiku-5.5} & default temperature \\
Embeddings & \texttt{google/gemini-embedding-2} & unit-length vectors, cosine similarity \\
\bottomrule
\end{tabular*}\par\endgroup\smallskip
\paragraph{Corpus construction.} We use the news articles distributed through \path{yixuantt/MultiHopRAG}. The chronological collection spans September through December 2023 and comprises 4,574 passages from 609 articles. The passage pools for MuSiQue and 2Wiki are those distributed through \path{osunlp/HippoRAG_2}. We construct a graph for each collection separately. All extraction policies use the same assignment of passages to ten batches within that collection. Changing the extraction policy may change the relation vocabulary available at later boundaries because the vocabulary is derived from the facts recorded by that policy.

\paragraph{Roles of the evaluators.} The applicability check asks whether an entity could have the property named by a question. The fulfillment check receives a ranked list of facts and must identify one that supplies the requested value. The equivalence judge compares the extracted value with a response generated without documents. In the downstream experiments, the judge compares the reader's answer with the benchmark reference. Repeating the fulfillment check on the 600 initial news rows reproduced 99.5\% of the decisions. This statistic measures repeatability with the same instructions and candidates.

\paragraph{Answer format.} The reader returns a short answer on a final line beginning with \texttt{Answer:}. The instructions allow a best guess when the available evidence is incomplete. The judge accepts equivalent expressions for the same fact, entity, or value. A partially correct answer receives zero. The corresponding closed-book condition uses the question alone. Because a correct response can arise from the reader's prior knowledge, we report complete passage retrieval separately from answer correctness.

\subsection{Examples from the chronological collection}
\par\smallskip\begingroup\centering\smalltab\renewcommand{\arraystretch}{1.10}
\captionsetup{hypcap=false}\captionof{table}{\textbf{Open questions answered by later reports.} Dates refer to reports in the collection. The final two rows ask about background information. The CEO entry records the answer associated with the earlier question.}\label{tab:examples}
\begin{tabular*}{\linewidth}{@{\extracolsep{\fill}}p{.53\linewidth}p{.43\linewidth}@{}}\toprule
\thd{Question and initial source} & \thd{Value in a subsequent report} \\
\midrule
What is the outcome of the Epic v.\ Google trial? (The Verge, 2023-11-07) & Epic won (The Verge, 2023-12-12) \\
Which team will Shohei Ohtani sign with? (Sporting News, 2023-11-27) & Los Angeles Dodgers (The New York Times, 2023-12-09) \\
Who is the CEO of OpenAI? (TechCrunch, 2023-10-13) & Sam Altman (TechCrunch, 2023-11-18) \\
When was Anthropic founded? & 2021 \\
\bottomrule
\end{tabular*}\par\endgroup\smallskip
The trial and signing in \cref{tab:examples} concern outcomes that the initial report leaves open. The founding date illustrates a different source of predictability. The date is fixed before the initial article appears, and a later description of the company supplies it. The time associated with fulfillment is the batch of the answering report in both cases. Where the value of an attribute can change, the table reproduces the value associated with the report in the experiment.

\paragraph{Inference costs.} Logged charges total approximately US\$150 for extraction, embeddings, reading, and evaluation. A reference build cost approximately US\$3--4 for news and US\$7.50 for MuSiQue. A full-history news build cost US\$4.90. The two Pro builds together cost US\$21.90. Checking 4,000 questions cost less than US\$1. The view and system selection experiments account for approximately US\$12 of the total. These costs reflect the hosted models and response cache used during the study.

\clearpage\subsection{The evidence supplied to each system}
The answer generator receives a user question and the evidence selected by one of the procedures in \cref{tab:access}. To isolate the contribution of an index, we construct the graph once and run two searches against it. One uses only the facts. The other also uses the wording of answered questions. Direct triple extraction provides a different comparison because changing the instructions for reading a passage can change which facts are present before retrieval begins.
\par\smallskip\begingroup\centering\smalltab\renewcommand{\arraystretch}{1.10}
\captionsetup{hypcap=false}\captionof{table}{\textbf{Inputs to the answering procedure.} The graph rows specify upper bounds per retrieval call. The passage budget for dense retrieval counts documents supplied to the reader.}\label{tab:access}
\begin{tabular*}{\linewidth}{@{\extracolsep{\fill}}p{.22\linewidth}p{.38\linewidth}p{.34\linewidth}@{}}\toprule
\thd{System}&\thd{Retrieval procedure}&\thd{Evidence for the reader}\\\midrule
Question alone & No retrieval & User question only\\
Dense retrieval & Rank passages by query similarity & Five or ten passages\\
Direct triples & Extract up to 12 triples per passage and retrieve through the fact index & Up to 25 facts and five passages\\
Q-PAIR without the question index & Construct triples through questions and retrieve through facts alone & Up to 25 facts and five passages\\
Indexed Q-PAIR & Retrieve through both facts and the questions they answer & Up to 25 facts and five passages\\
Q-PAIR with history & Construct the graph with earlier facts and questions, then use both indexes & Up to 25 facts and five passages\\
Support passages & Use benchmark annotations & Annotated source text\\\bottomrule\end{tabular*}\par\endgroup\smallskip

\paragraph{Fact and question indexes.} For each user question the retriever computes cosine similarity to the fact embeddings. When the question index is enabled, it performs a second search over answered questions. Each retrieved question points to the facts that support its answer. These links bring evidence into the candidate set even when the user's wording differs substantially from the text of the triple. The 15 retrieved questions and 15 retrieved facts are limits on the initial searches. They need not correspond to 30 distinct facts because their results can overlap and a question can have multiple supporting facts.

\paragraph{Neighborhood scores.} Let $u$ be the query, $s(f,u)$ the score of a seed, and $z_g$ and $z_u$ the unit-normalized embeddings of a neighboring fact and the query. The score assigned to the neighbor through this seed is
\begin{equation}\label{eq:neighbor}
 s(g\mid f,u)=\tfrac12\big(s(f,u)+z_g^\top z_u\big).
\end{equation}
For example, a seed score of 0.8 and a neighbor similarity of 0.4 give a candidate score of 0.6 under \cref{eq:neighbor}. This example is illustrative. Eligibility for a join determines which candidates receive this score. Their scores then determine whether they remain in the limited context presented to the reader.

\subsection{Isolating access to a fixed set of facts}
\par\smallskip\begingroup\centering\smalltab\renewcommand{\arraystretch}{1.10}
\captionsetup{hypcap=false}\captionof{table}{\textbf{Paired accuracy differences on 1,000 questions per benchmark.} Estimates are in percentage points with 95\% question bootstrap intervals. The first two rows distinguish access to the index from a change in extraction.}\label{tab:accessci}
\begin{tabular*}{\linewidth}{@{\extracolsep{\fill}}lrr@{}}\toprule
\thd{Candidate minus comparator}&\thd{MuSiQue}&\thd{2Wiki}\\\midrule
Indexed Q-PAIR $-$ Q-PAIR without the question index & \est{+2.9}{+0.8}{+5.1}&\est{+2.7}{+1.2}{+4.2}\\
Q-PAIR without the question index $-$ direct triples &\est{+0.7}{-1.8}{+3.1}&\est{-0.1}{-1.7}{+1.6}\\
Indexed Q-PAIR $-$ direct triples &\est{+3.6}{+1.1}{+6.0}&\est{+2.6}{+1.0}{+4.4}\\
Indexed Q-PAIR $-$ dense retrieval at five passages &\est{+1.1}{-1.4}{+3.6}&\est{+3.5}{+1.6}{+5.4}\\
Indexed history graph $-$ indexed reference graph &\est{+1.1}{-0.9}{+3.1}&\est{-0.1}{-1.3}{+1.2}\\\bottomrule\end{tabular*}\par\endgroup\smallskip

The first two rows of \cref{tab:accessci} sum to the third before rounding. For example, on MuSiQue, 2.9 points of the 3.6-point difference arise when the same extracted facts become accessible through questions. The other 0.7 points arise when the mechanism for constructing facts changes while retrieval uses only the fact index. These comparisons share questions and intermediate systems. We obtain the uncertainty for the combined contrast directly from the paired outcomes, since adding the endpoints of the two intervals would ignore their dependence.

\paragraph{Sequential retrieval.} A planner may specify up to four subquestions. The system substitutes prior answers before embedding the next query. The resulting retrieval budget applies at each step. Each step has the same retrieval budget under both expansion policies. A plan may retrieve more evidence in total than a single search because it can issue several queries.

\clearpage\section{Matched predictions and the effect of prior context}\label{app:controls}\setcounter{table}{0}\setcounter{figure}{0}\setcounter{equation}{0}
\subsection{Construction of the comparison population}
The unit of comparison in H1 is a pair of questions about the same entity with the same cutoff for subsequent evidence. The model poses one question while reading a passage. We construct the other after extraction by changing the subject of a question posed elsewhere. We require at least one later fact about the subject so that the two questions can be assessed against the same evidence. The fact can concern an entirely different relation, in which case both questions may remain unanswered.

\begin{algorithmic}[1]
\Require Issued question $q$ with subject $e$, type $\tau$, relation $r$, and issuance batch $t$; verification graph $j$
\State Collect the later occurrences $R_t^j(e)$ in which $e$ appears as either argument.
\If{$R_t^j(e)$ is empty} \State Exclude the question from the conditional estimate. \EndIf
\State Form the donor pool from questions mentioning their own subject and having a different normalized subject and relation.
\State For typed controls, restrict to the lowercased type $\tau$, falling back to the full pool if necessary.
\For{each of up to eight candidate questions in draw order}
\State Replace the donor's subject in the question text with $e$.
\State Retain the first draw for the type comparison and the first applicable draw for the main comparison.
\EndFor
\State If no applicable draw exists, omit the pair from the applicable-control estimate.
\For{each member of the matched pair}
\State Rank $R_t^j(e)$ using that member's wording and retain at most 30 facts.
\State Ask the checker to identify the fact supplying the value and return a binary judgment.
\EndFor
\State Record the issued outcome minus the control outcome with the normalized subject identifier.
\end{algorithmic}

\paragraph{Example of matching.}
Consider the question about Mira Vale's birthplace in \cref{tab:illustrate}. A donor question about the population of a town could be drawn without a type restriction. Substituting a person's name makes the question inappropriate. A question about another person's place of study yields an applicable alternative. If both facts from batch 5 are recorded, both questions receive credit and their paired difference is zero. If only the birthplace is recorded, the difference is one. The same later evidence pool is available in both checks, but the questions can retrieve different candidates from it.
\par\smallskip\begingroup\centering\smalltab\renewcommand{\arraystretch}{1.10}
\captionsetup{hypcap=false}\captionof{table}{\textbf{Initial control study.} Fulfillment in percent among 600 sampled questions per corpus, before the subject-name exclusion.}\label{tab:early}
\begin{tabular*}{\linewidth}{@{\extracolsep{\fill}}lrrrr@{}}\toprule\thd{Collection}&\thd{Issued}&\thd{Any type}&\thd{Same type}&\thd{Applicable}\\\midrule
News&14.7&4.7&9.9&12.8\\MuSiQue&11.7&4.0&7.4&9.0\\2Wiki&16.3&8.5&12.6&15.8\\\bottomrule\end{tabular*}\par\endgroup\smallskip
\subsection{Sensitivity to question overlap and repeated values}
The initial samples in \cref{tab:early} motivated the applicable control. An applicable question may still restate the original information need even when its predicate has a different name. In these samples, 1--5\% of applicable controls paraphrased the issued question, and 19--39\% matched a question the model asked about the same subject in another passage. Excluding these cases yielded differences close to zero on news and 2Wiki and $+3.3$ \ci{+0.0}{+6.8} points on MuSiQue. This restriction changes the population because entities with many plausible questions have more opportunities for overlap.

\paragraph{Subject names and new values.} The planned analysis used the original checker. The subsequent subject-name rule excludes answers identical to the normalized subject and triples relating an entity to itself. A separate test asks whether the subject and proposed answer value were already connected by the end of the issuance batch. We check for the normalized pair in either order across relation labels. An existing link under another predicate therefore counts as a previously observed association. A newly observed association can still describe an established fact in the world.

\paragraph{Weighting across collections.} The three fresh estimates use 3,145, 2,918, and 2,303 pairs. Averaging the collection estimates gives each collection equal influence. Within a collection each eligible pair contributes equally. Printed percentages are rounded separately, so a difference computed from the displayed rates can differ slightly from the reported estimate.

\clearpage\subsection{Question selection and the graph used for verification}
In the notation $g_{hj}$, the first subscript identifies the policy used to generate questions and the second identifies the policy used to construct the graph for verification. The reference policy ($0$) receives the passage and predicate names. The full-history policy ($H$) also receives earlier facts and open questions. Thus $g_{H0}$ evaluates the predictions made with prior context against the reference graph. The following identity relates the two comparisons for H2,
\begin{equation}\label{eq:accounting}
 g_{HH}-g_{00}=(g_{H0}-g_{00})+(g_{HH}-g_{H0}).
\end{equation}
The first term in \cref{eq:accounting} changes which policy generates the questions while holding the graph fixed. The second holds the generation policy fixed and changes the graph used for verification. Changing the graph can also change which questions qualify. The identity describes the observed estimates and does not require that all three populations contain identical rows.
\par\smallskip\begingroup\centering\smalltab\renewcommand{\arraystretch}{1.09}
\captionsetup{hypcap=false}\captionof{table}{\textbf{Fulfillment gaps and changes in gaps for batches 1--8.} All entries are percentage points with 95\% entity bootstrap intervals. The fourth and sixth columns give the changes relative to the reference policy.}\label{tab:decomp}
\begin{tabular*}{\linewidth}{@{\extracolsep{\fill}}lrrrrr@{}}\toprule
\thd{Collection}&$g_{00}$&$g_{HH}$&$g_{HH}-g_{00}$&$g_{H0}$&$g_{H0}-g_{00}$\\\midrule
News & \est{+2.9}{+1.3}{+4.6} & \est{+7.9}{+4.8}{+11.4} & \est{+5.0}{+1.5}{+8.7} & \est{+1.7}{-0.2}{+3.7} & \est{-1.2}{-3.6}{+1.4} \\
2Wiki & \est{+2.0}{+0.3}{+3.8} & \est{+6.7}{+4.9}{+8.5} & \est{+4.6}{+2.3}{+7.0} & \est{+2.9}{+1.0}{+4.9} & \est{+0.9}{-1.7}{+3.4} \\
MuSiQue & \est{-0.2}{-1.8}{+1.3} & \est{+0.9}{-0.8}{+2.6} & \est{+1.1}{-1.0}{+3.2} & \est{-4.0}{-5.8}{-2.2} & \est{-3.8}{-6.0}{-1.7} \\\bottomrule\end{tabular*}\par\endgroup\smallskip

On news, the full-history comparison uses 3,401 rows on the model's own graph. Checking the same questions on the reference graph yields 3,402 rows from 815 entities. The reference policy contributes 2,736 rows from 888 entities. Substituting the estimates from \cref{tab:decomp} gives $5.0=(-1.2)+6.2$ points. The 6.2 points are the difference between the 7.9-point gap on the history graph and the 1.7-point gap on the reference graph. Interpreting it as a causal effect on an individual question would additionally require controlling which entities recur and which questions are eligible in each graph.

\subsection{Context ablations and examples supplied in the prompt}
\par\smallskip\begingroup\centering\smalltab\renewcommand{\arraystretch}{1.09}
\captionsetup{hypcap=false}\captionof{table}{\textbf{Separating prior facts and prior questions.} The two rates describe the model's own graph. The last two columns give changes relative to the reference gap on the indicated graph.}\label{tab:policies}
\begin{tabular*}{\linewidth}{@{\extracolsep{\fill}}llrrrr@{}}\toprule
\thd{Corpus}&\thd{Context supplied}&\thd{Issued (\%)}&\thd{Control (\%)}&\thd{Own graph}&\thd{Reference graph}\\\midrule
News & facts and questions & 17.0 & 9.0 & \est{+5.0}{+1.5}{+8.7} & \est{-1.2}{-3.6}{+1.4} \\
 & questions only & 20.7 & 10.6 & \est{+7.1}{+2.1}{+12.8} & \est{+1.0}{-3.0}{+5.4} \\
 & facts only & 10.4 & 8.7 & \est{-1.3}{-3.6}{+1.0} & \est{-1.5}{-3.7}{+0.8} \\
2Wiki & facts and questions & 19.2 & 12.5 & \est{+4.6}{+2.3}{+7.0} & \est{+0.9}{-1.7}{+3.4} \\
 & questions only & 14.8 & 10.6 & \est{+2.1}{-0.1}{+4.4} & \est{-1.1}{-3.4}{+1.3} \\
 & facts only & 16.4 & 12.7 & \est{+1.7}{-0.6}{+3.9} & \est{+2.1}{-0.0}{+4.1} \\
 & facts, questions and examples & 23.0 & 13.4 & \est{+7.6}{+5.1}{+10.0} & \est{+3.9}{+1.5}{+6.4} \\\bottomrule\end{tabular*}\par\endgroup\smallskip

The comparison of prior questions with prior facts in \cref{tab:policies} is most pronounced on news. On 2Wiki, the changes on the model's own graph are similar for the two components. Supplying examples along with both components increases the matched gap on the reference graph by 3.9 points on 2Wiki. We evaluated this additional combination on news and 2Wiki.
\par\smallskip\begingroup\centering\smalltab\renewcommand{\arraystretch}{1.09}
\captionsetup{hypcap=false}\captionof{table}{\textbf{Context during extraction.} News batches 1--8 with the subject-name exclusion. Rates are percentages and gaps are percentage points. We evaluate each system on its own graph.}\label{tab:newscontext}
\begin{tabular*}{\linewidth}{@{\extracolsep{\fill}}lrrrr@{}}
\toprule
\thd{Context}&\thd{Rows}&\thd{Issued}&\thd{Applicable}&\thd{Gap [95\% interval]} \\
\midrule
Reference & 2,736 & 11.0 & 8.1 & \est{+2.9}{+1.3}{+4.6} \\
Examples, no history & 2,718 & 13.0 & 9.2 & \est{+3.8}{+1.9}{+5.8} \\
History & 3,401 & 17.0 & 9.0 & \est{+7.9}{+4.8}{+11.4} \\
History and examples & 3,333 & 19.4 & 10.2 & \est{+9.2}{+6.1}{+13.0} \\
\bottomrule\end{tabular*}\par\endgroup\smallskip
\paragraph{Effect of examples on news.} Adding examples to full history changes the gap on the model's own graph by $+1.3$ \ci{-1.5}{+4.1} points. The combined policy changes the gap on the reference graph by $+0.8$ \ci{-2.1}{+4.0} relative to the reference policy. In the planned comparison across all eligible batches with the original checker, examples alone raise the issued rate from 11.9\% to 16.0\% and the control rate from 10.5\% to 14.1\%. The resulting change is $+0.6$ \ci{-1.7}{+2.9} points. The difference in the analysis populations accounts for the distinct reference rates in \cref{tab:newscontext,tab:fresh}.

\paragraph{Questions about pending events.} In an exploratory news sample of 600 questions, requesting unresolved event outcomes increased their share from 2\% to 21\%. Their fulfillment rate was 19.4\%, compared with 10.3\% for background questions and 18.3\% for applicable event controls. Across all questions under this prompt, the gap was $-0.7$ \ci{-4.1}{+2.7} points. The prompt changes the composition of both the predictions and the pool of plausible alternatives.

\clearpage\section{Relation views and the integration of evidence across passages}\label{app:views}\setcounter{table}{0}\setcounter{figure}{0}\setcounter{equation}{0}
\subsection{Assigning facts to views}
Each of the 12 views in H4 contains the facts whose predicate names fall in the same semantic cluster. For instance, two different books can contribute facts to the same view because both have an authorship relation. Two facts about the same author can belong to different views when one describes authorship and the other describes birthplace. We estimate the partition from predicate names and counts separately for each completed graph. We hold the partition fixed throughout the retrieval comparisons and use no benchmark questions, answers, or support annotations to construct it.

Let $n_r$ be the number of occurrences of relation $r$. We replace underscores with spaces before embedding the name and normalize the embedding $z_r$ to unit length. We initialize 12 centers by sampling names without replacement with probabilities proportional to $n_r$, using random seed zero. At each of 50 iterations we assign a name to the center with maximum inner product and recompute the direction of each nonempty center,
\begin{equation}\label{eq:cluster}
 c(r)=\arg\max_{k\in\{1,\ldots,12\}} z_r^\top \mu_k,\qquad
 \mu_k\leftarrow\frac{\sum_{r:c(r)=k}n_r z_r}{\left\|\sum_{r:c(r)=k}n_r z_r\right\|_2}.
\end{equation}
Weighting by $n_r$ in \cref{eq:cluster} allows a predicate used by many facts to exert proportionately greater influence on the direction of its cluster. Each occurrence inherits the final assignment of its predicate. Each fact belongs to one view, but an entity can appear in several. Cross-view joins follow these shared entities without changing which facts belong to each view.

\subsection{Constructing candidates at query time}
Let $B$ be the union of the seed facts obtained from the fact and question indexes. A seed can contribute neighbors through either endpoint, provided that the connecting entity satisfies the degree limit. For a join policy $m$, the candidate set before ranking is
\begin{equation}\label{eq:pool}
 C_m(B)=B\cup\bigcup_{f\in B}J_m(f),\qquad C_0(B)\subseteq C_S(B)\subseteq C_M(B).
\end{equation}
The inclusion in \cref{eq:pool} holds because all policies begin with the same seeds. It need not hold for the final list of 25 facts. A highly ranked neighbor can replace a seed or another neighbor. Consequently, a larger candidate set can improve access to a second passage while reducing the number of facts retained from the first.
\begin{center}
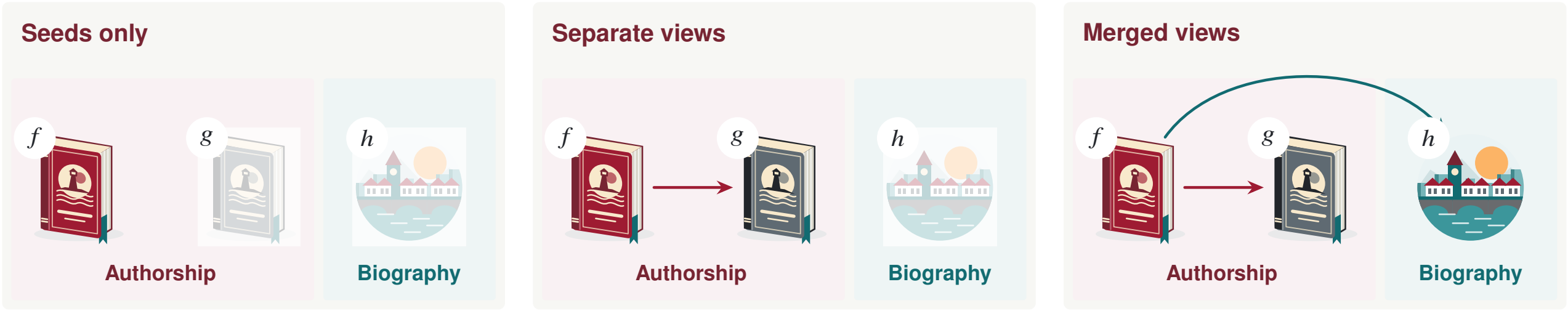

\begin{tikzpicture}[viz]
\foreach \x/\name/\mode in {0/{Seeds only}/0,57/{Separate views}/1,114/{Merged views}/2}{
\begin{scope}[shift={(\x,0)}]
\fill[Sand!21,rounded corners=2pt] (0,0) rectangle (54,33);
\node[capR,text=Clay] at (2,29.5){\name};
\fill[Crimson!6,rounded corners=1pt] (1,1) rectangle (33.5,24.8);\fill[Teal!7,rounded corners=1pt] (34.5,1) rectangle (53,24.8);
\node[rc,text=Clay] at (17,3.7){Authorship};\node[rc,text=Teal] at (43.7,3.7){Biography};
\coverArt{8}{13.1}{.48}\begin{scope}\colorlet{Crimson}{Iron}\colorlet{Clay}{Ink}\coverArt{26.5}{13.1}{.48}\end{scope}\cityArt{43.7}{13.1}{.48}
\ifnum\mode>0\draw[edgeR,Crimson] (13,13.1)--(21.5,13.1);\else\fill[white,opacity=.75] (21,6.8) rectangle (32,19.5);\fi
\ifnum\mode>1\draw[edgeR,Teal] (10.9,18.5)..controls(17,27)and(34,27)..(41.1,18.8);\else\fill[white,opacity=.73] (37.6,6.8) rectangle (49.8,19.5);\fi
\foreach \u/\s in {8/f,26.5/g,43.7/h}{\fill[white] (\u-4.5,18.4) circle(2.25);\node[rc] at (\u-4.5,18.4){$\s$};}
\end{scope}}
\end{tikzpicture}\par
\captionsetup{hypcap=false}\captionof{figure}{\textbf{Candidate facts under three search policies in Q-PAIR.} Two books share an author. The biography supplies her birthplace. The initial search returns authorship fact $f$. A search within its view adds $g$. The merged search follows the author across views to reach $h$. Faded symbols denote facts outside the candidate set.}\label{fig:mergeapp}
\end{center}
\paragraph{Worked comparison.} Suppose that the only seed $f$ identifies the author of a book. A second fact $g$ gives another work by the same author and belongs to the same view. A third fact $h$ gives the author's birthplace and belongs to a different view. With an eligible author node, the three candidate sets in \cref{fig:mergeapp} are $\{f\}$, $\{f,g\}$, and $\{f,g,h\}$. If $h$ is independently retrieved as a seed, all three procedures have access to it. This case explains why a question can require two kinds of relations yet receive the same answer under each policy.

\subsection{Defining connectivity before evaluation}
For question $i$, let $\mathcal{D}_i$ be its annotated supporting passages. For each $p\in \mathcal{D}_i$ construct the set $U_p$ of subject and object entities that occur in its facts and have degree at most 60. Form an undirected graph with vertex set $\mathcal{D}_i$ and an edge between $p$ and $p'$ when $U_p\cap U_{p'}\ne\varnothing$. Starting at any vertex, traverse this graph. We assign $L_i=1$ when $|\mathcal{D}_i|\geq 2$ and the traversal visits every vertex. A passage with no eligible entities is an isolated vertex. The linked set is computed once and reused for every paired comparison.

For three supporting passages, connectivity can hold when the first and third share no entity but each shares one with the middle passage. Retrieval from a single seed may require more than one step to reach all three. Connectivity identifies a structural opportunity, while complete passage retrieval measures whether the procedure realizes it within the available budget.

\clearpage\subsection{Answer accuracy and recovery of supporting passages}
Let $\mathcal{D}_i$ contain the annotated passages and let $R_{im}$ be the passages returned for question $i$ under search policy $m$. Complete support retrieval is the mean of $\mathbf{1}\{\mathcal{D}_i\subseteq R_{im}\}$ over questions. For a plan, $R_{im}$ includes passages retrieved across steps. A reader may answer correctly with partial evidence or give an incorrect answer despite receiving all of the annotated passages. We therefore keep this measure distinct from judged answer accuracy.
\par\smallskip\begingroup\centering\smalltab\renewcommand{\arraystretch}{1.10}
\captionsetup{hypcap=false}\captionof{table}{\textbf{Accuracy and complete support retrieval (\%).} All covers 1,000 user questions per corpus. Linked gives accuracy on 367 MuSiQue and 495 2Wiki questions. All gold measures recovery of every supporting passage across the full set. In both plan rows, earlier answers enter the next query without automatically adding facts about those answers.}\label{tab:mergesupp}
\begin{tabular*}{\linewidth}{@{\extracolsep{\fill}}lrrrrrr@{}}
\toprule
 & \multicolumn{3}{c}{MuSiQue} & \multicolumn{3}{c}{2Wiki} \\
\cmidrule(lr){2-4}\cmidrule(l){5-7}
\thd{Join policy} & All & Linked & All gold & All & Linked & All gold \\
\midrule
None & 63.2 & 70.6 & 38.3 & 85.4 & 77.8 & 55.9 \\
None, filled to 25 facts & 64.4 & 71.7 & 38.7 & 85.3 & 77.6 & 55.8 \\
Within each view & 63.2 & 70.0 & 38.1 & 87.1 & 81.6 & 64.8 \\
Across views (merged) & 64.3 & 74.7 & 41.9 & 89.7 & 85.3 & 80.5 \\
Merged, with the offline path view & 63.6 & 74.9 & 41.2 & 89.7 & 85.7 & 85.8 \\
Path plan, no join & 69.5 & 74.9 & 69.3 & 89.7 & 85.9 & 95.2 \\
Path plan, merged & 70.4 & 76.8 & 70.6 & 88.9 & 84.6 & 99.3 \\
\bottomrule
\end{tabular*}\par\endgroup\smallskip
\begin{center}
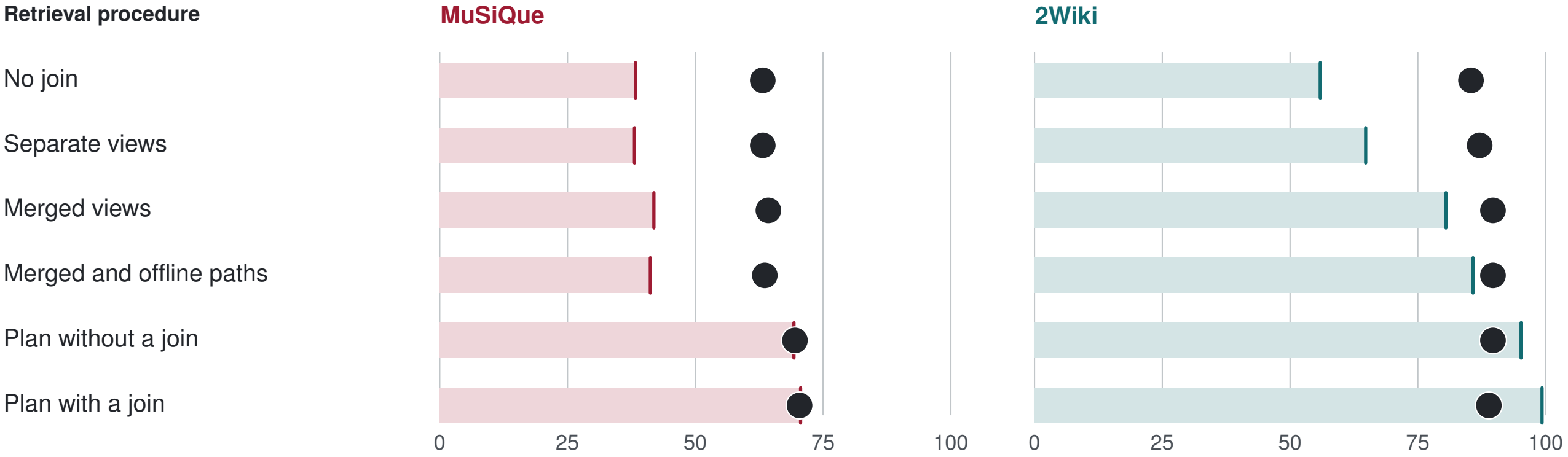

\begin{tikzpicture}[viz]
\node[head] at (0,47){Retrieval procedure};
\foreach \x/\nm/\clr in {47/MuSiQue/Indigo,111/2Wiki/Sea}{
\node[capR,text=\clr] at (\x,47){\nm};
\foreach \v in {0,25,50,75,100}{\draw[Rule] (\x+.55*\v,4)--(\x+.55*\v,43);\node[tick] at (\x+.55*\v,1){\v};}}
\foreach \y/\nm/\a/\b/\c/\d in {40/{No join}/38.3/63.2/55.9/85.4,33/{Separate views}/38.1/63.2/64.8/87.1,26/{Merged views}/41.9/64.3/80.5/89.7,19/{Merged and offline paths}/41.2/63.6/85.8/89.7,12/{Plan without a join}/69.3/69.5/95.2/89.7,5/{Plan with a join}/70.6/70.4/99.3/88.9}{
\node[item] at (0,\y){\nm};\foreach \x/\v/\w/\cl in {47/\a/\b/Indigo,111/\c/\d/Sea}{
\fill[\cl!18] (\x,\y-1.9) rectangle (\x+.55*\v,\y+1.9);
\draw[\cl,line width=1pt] (\x+.55*\v,\y-1.9)--(\x+.55*\v,\y+1.9);
\filldraw[fill=Navy,draw=white] (\x+.55*\w,\y) circle(1.45);}}
\end{tikzpicture}\par
\captionsetup{hypcap=false}\captionof{figure}{\textbf{Retrieval of supporting passages and answer accuracy.} Bars give the percentage of questions for which the retriever returns all supporting passages. Dots give the percentage of correct answers. Both percentages use the full benchmark. The two measures can differ in either direction.}\label{fig:coverage}
\end{center}
\paragraph{Errors by availability of supporting evidence.} Of 357 errors by the indexed, merged system on MuSiQue, 281 occur when at least one supporting passage is absent. Among the 367 linked questions, 49 errors occur with incomplete evidence. On 2Wiki, 23 of 103 errors occur with incomplete evidence. These counts characterize the scope for improving passage coverage. They do not imply that providing a missing source would correct each such error.

\paragraph{Controlling the amount of evidence.} On 2Wiki the seed-only system returns 4.7 passages on average and the merged system returns 4.8. An exploratory control fills the fact budget to 25 with the next highest ranked facts. Relative to this control, merging changes full-set accuracy by $-0.1$ \ci{-2.0}{+1.8} points on MuSiQue and $+4.4$ \ci{+2.8}{+6.1} on 2Wiki. The corresponding linked estimates are $+3.0$ \ci{0.0}{+6.1} and $+7.7$ \ci{+4.7}{+10.7}. The comparison with separate views in \cref{tab:joins} controls the amount of evidence while retaining expansion within each view.

\paragraph{Alternative comparisons.} Outside the linked subset, merging relative to no join changes accuracy by $-0.6$ \ci{-3.1}{+1.8} points on MuSiQue and $+1.2$ \ci{-0.6}{+3.0} on 2Wiki. Restricting expansion to the seed's view changes full-set accuracy relative to no join by 0.0 and $+1.7$ \ci{+0.4}{+3.0} points. Under a plan, the merged procedure relative to no join yields $+1.9$ \ci{-1.3}{+5.1} and $-1.2$ \ci{-3.3}{+0.8} points on linked questions. Forcing retrieval of facts about earlier subanswers changes full-set accuracy under the merged plan by $-1.9$ \ci{-3.5}{-0.3} and $0.0$ \ci{-0.7}{+0.7} points.

\paragraph{Offline path index.} We enumerate pairs $(x,r_1,e),(e,r_2,o)$ from distinct passages with three distinct entities and require that the shared entity $e$ have degree at most 60. The index contains 71,568 paths on MuSiQue and 18,200 on 2Wiki. The nearest 15 paths contribute facts before expansion. The final limits remain 25 facts and five passages. \Cref{fig:coverage} shows why the increase in complete passage retrieval on 2Wiki can coexist with an unchanged accuracy estimate.

\clearpage\section{Generation of evaluation questions and selection of retrieval systems}\label{app:decision}\setcounter{table}{0}\setcounter{figure}{0}\setcounter{equation}{0}
\subsection{From paths to questions}
We generate the multi-hop test questions for H5 from completed paths, after the extractor has recorded its open questions and indexed facts by the questions they answer. An agent with a graph but no external labels could generate questions from that graph and use its answers to choose among retrieval procedures. We test this proposal by separating question generation from system evaluation. Once a graph supplies a test question, every system answers that question, including systems with no knowledge graph. We compare the resulting choices with those obtained from the original benchmark questions. In the procedure below, the extraction model serves as the question writer. The bridge is the entity $e$ shared by the two facts.

\begin{algorithmic}[1]
\Require Graph, path population, target sample size, question writer, reader, and judge
\State Shuffle eligible two-edge paths from distinct source passages.
\State Restrict candidate sampling to at most one path per intermediate entity within a set.
\For{each candidate $(x,r_1,e),(e,r_2,o)$ with source passages $p_1,p_2$}
\State Show the writer the two facts and both passages.
\State Request a question naming $x$ and describing $e$ through its relation to $x$, with target answer $o$.
\State Skip the path if the writer declines it or if the question contains the bridge or answer string.
\State Supply both passages and the proposed question to the reader.
\State Retain the question if the judge accepts the reader's response as equivalent to $o$.
\State Stop when the required number of valid questions has been collected.
\EndFor
\end{algorithmic}

\paragraph{Sampling strata.} For each benchmark, we select 400 paths from the indexed graph for which the model asked an open question about $e$ when it read the first passage. We select 200 additional paths from the remaining pool. The plain-triple graph supplies a separate set of 200 items. Of 2,400 candidate paths on MuSiQue, 1,543 passed the writer and reader checks. We take the first qualifying items in the shuffled order up to each target size. The validation step establishes that the selected reader can answer with the two passages. It can also favor paths for which the reader can readily interpret the supplied text.

\paragraph{Example.} The authorship and birthplace facts in \cref{tab:illustrate} yield the question \emph{Where was the author of North Harbor born?} Here the book is $x$, the author is $e$, and the city is $o$. A question naming Mira Vale would reveal the bridge, and a question naming Linton would expose the answer. The two string checks exclude these shortcuts. A valid item can still be answered from prior knowledge. The closed-book row in \cref{tab:sysfull} quantifies how often the reader succeeds with only the question.

\subsection{Accuracy by question population}
\par\smallskip\begingroup\centering\smalltab\renewcommand{\arraystretch}{1.10}
\captionsetup{hypcap=false}\captionof{table}{\textbf{Accuracy by question source (\%).} External denotes the 1,000 benchmark items. The Q-PAIR and Triples columns report accuracy on questions generated from the indexed Q-PAIR graph and from directly extracted triples, respectively. An anchored plan also retrieves facts about the answers to earlier subquestions. Text denotes 368 exploratory MuSiQue questions written from passage pairs without a graph.}\label{tab:sysfull}
\begin{tabular*}{\linewidth}{@{\extracolsep{\fill}}lrrrrrrr@{}}
\toprule
 & \multicolumn{4}{c}{MuSiQue} & \multicolumn{3}{c}{2Wiki} \\
\cmidrule(lr){2-5}\cmidrule(l){6-8}
Structure & External & Q-PAIR & Triples & Text & External & Q-PAIR & Triples \\
\midrule
Closed book & 39.3 & 54.2 & 55.0 & 70.9 & 68.1 & 51.5 & 52.5 \\
Dense retrieval, 5 passages & 63.2 & 84.7 & 83.5 & 97.6 & 86.2 & 82.0 & 84.0 \\
Dense retrieval, 10 passages & 67.9 & 86.3 & 85.0 & 98.6 & 87.4 & 82.3 & 85.0 \\
Graph of plain triples & 60.7 & 85.0 & 92.5 & 96.2 & 87.1 & 87.7 & 91.0 \\
Q-PAIR, no question index & 61.4 & 94.0 & 84.0 & 97.3 & 87.0 & 91.3 & 89.0 \\
Q-PAIR, question index & 64.3 & 94.8 & 85.5 & 97.8 & 89.7 & 94.2 & 92.5 \\
Q-PAIR, history and index & 65.4 & 89.0 & 89.0 & 98.1 & 89.6 & 93.7 & 92.0 \\
Dense with path plan & 70.6 & 84.2 & 83.5 & 95.9 & 90.2 & 92.2 & 90.5 \\
Q-PAIR with anchored plan & 68.5 & 91.7 & 87.0 & 96.5 & 88.9 & 94.3 & 92.5 \\
Q-PAIR with path view & 63.6 & 96.0 & 88.5 & 97.8 & 89.7 & 95.3 & 92.5 \\
\bottomrule
\end{tabular*}\par\endgroup\smallskip
\paragraph{Reading the columns.} The Q-PAIR and Triples columns identify the source of the questions. Each row identifies a system that answers them. For example, the MuSiQue row for plain triples gives 85.0\% on questions generated from the indexed Q-PAIR graph and 92.5\% on questions generated from directly extracted triples. The anchored plan in this comparison uses earlier answers to retrieve additional facts at each subsequent step. The expansion experiment in \cref{tab:mergesupp} disables that additional mechanism in both planned conditions to isolate the effect of ordinary graph expansion. On MuSiQue the reader achieves 68.5\% with this additional retrieval step and 70.4\% with the merged plan that omits it.\quad\textbf{Questions generated directly from text.} In an exploratory MuSiQue condition we pair a passage with another passage whose title it mentions. The writer generates a question whose answer appears in the second passage. This produces 368 items without relying on a graph. Across retrieval systems, accuracy ranges from 95.9\% to 98.6\%, leaving little variation among the systems on this population.

\clearpage\subsection{Decisions about individual changes}
We specify eight candidate changes to compare the recommendations obtained with generated and benchmark questions. For each change, the incumbent supplies the reference accuracy. All comparisons on a given population are paired by question. An interval wholly above zero favors adopting the candidate. An interval wholly below zero favors the incumbent. When the interval includes zero, the evidence leaves the decision unresolved. We treat this third outcome separately when computing agreement.
\par\smallskip\begingroup\centering\smalltab\renewcommand{\arraystretch}{1.10}
\captionsetup{hypcap=false}\captionof{table}{\textbf{The eight system choices.} The indexed graph uses the reference extractor unless history is explicitly specified. A plan retrieves evidence for successive subquestions.}\label{tab:choices}
\begin{tabular*}{\linewidth}{@{\extracolsep{\fill}}cll@{}}\toprule
\thd{ID}&\thd{Incumbent}&\thd{Candidate}\\\midrule
1&Q-PAIR with only the fact index&Q-PAIR with the answered-question index\\
2&Direct extraction of triples&Indexed Q-PAIR\\
3&Dense retrieval of five passages&Indexed Q-PAIR\\
4&Dense retrieval of five passages&Dense retrieval of ten passages\\
5&Indexed Q-PAIR in one retrieval step&Indexed Q-PAIR with the anchored plan\\
6&Dense retrieval with a plan&Indexed Q-PAIR with the anchored plan\\
7&Indexed Q-PAIR with reference extraction&Indexed Q-PAIR with full history\\
8&Indexed Q-PAIR with a query-time join&The same system with an offline path index\\\bottomrule\end{tabular*}\par\endgroup\smallskip

\par\smallskip\begingroup\centering\smalltab\renewcommand{\arraystretch}{1.10}
\captionsetup{hypcap=false}\captionof{table}{\textbf{Candidate minus incumbent in points.} Positive intervals favor adoption, negative intervals favor the incumbent, and intervals containing zero defer the decision. Decisions use 5,000 paired resamples of questions.}\label{tab:decide}
\begin{tabular*}{\linewidth}{@{\extracolsep{\fill}}lrrrr@{}}\toprule&\multicolumn{2}{c}{\thd{MuSiQue}}&\multicolumn{2}{c}{\thd{2Wiki}}\\\cmidrule(lr){2-3}\cmidrule(lr){4-5}
\thd{Change}&\thd{Internal}&\thd{External}&\thd{Internal}&\thd{External}\\\midrule
1 & \est{+0.8}{-0.8}{+2.5} & \est{+2.9}{+0.8}{+5.1} & \est{+2.8}{+1.0}{+4.7} & \est{+2.7}{+1.2}{+4.2} \\
2 & \est{+9.8}{+7.0}{+12.7} & \est{+3.6}{+1.1}{+6.0} & \est{+6.5}{+4.2}{+9.0} & \est{+2.6}{+1.0}{+4.4} \\
3 & \est{+10.2}{+7.2}{+13.0} & \est{+1.1}{-1.4}{+3.6} & \est{+12.2}{+9.0}{+15.3} & \est{+3.5}{+1.6}{+5.4} \\
4 & \est{+1.7}{-0.7}{+4.0} & \est{+4.7}{+2.8}{+6.7} & \est{+0.3}{-1.5}{+2.2} & \est{+1.2}{-0.2}{+2.5} \\
5 & \est{-3.2}{-5.3}{-0.8} & \est{+4.2}{+1.6}{+6.8} & \est{+0.2}{-1.8}{+2.2} & \est{-0.8}{-2.3}{+0.7} \\
6 & \est{+7.5}{+4.8}{+10.3} & \est{-2.1}{-4.5}{+0.3} & \est{+2.2}{+0.7}{+3.8} & \est{-1.3}{-2.6}{0.0} \\
7 & \est{-5.8}{-8.2}{-3.5} & \est{+1.1}{-0.9}{+3.1} & \est{-0.5}{-2.2}{+1.3} & \est{-0.1}{-1.3}{+1.2} \\
8 & \est{+1.2}{-0.3}{+2.7} & \est{-0.7}{-2.2}{+0.8} & \est{+1.2}{-0.3}{+2.8} & \est{0.0}{-0.9}{+1.0} \\\bottomrule\end{tabular*}\par\endgroup\smallskip
\newcommand{\decisiontile}[3]{\ifnum#3=1\def\dc{Sea}\def\ds{+}\else\ifnum#3=0\def\dc{Slate}\def\ds{\circ}\else\def\dc{Crimson}\def\ds{-}\fi\fi
\fill[\dc!14,rounded corners=1pt] (15.75+7.3*#1,#2-3.25) rectangle ++(6.5,6.5);\node[text=\dc,font=\sffamily\small] at (19+7.3*#1,#2){$\ds$};}
\begin{center}
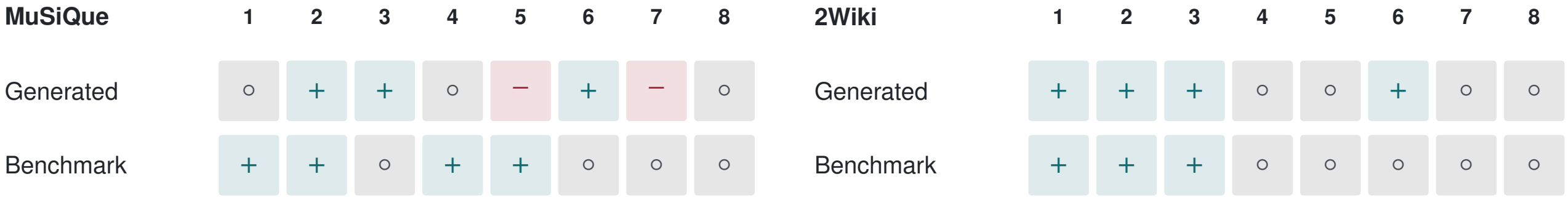

\begin{tikzpicture}[viz]
\foreach \x/\nm/\a/\b in {0/MuSiQue/{0,1,1,0,-1,1,-1,0}/{1,1,0,1,1,0,0,0},87/2Wiki/{1,1,1,0,0,1,0,0}/{1,1,1,0,0,0,0,0}}{
\begin{scope}[shift={(\x,0)}]
\node[capR] at (0,21){\nm};\node[item] at (0,13){Generated};\node[item] at (0,5){Benchmark};
\foreach \i in {1,...,8}{\node[rc] at (19+7.3*\i,21){\i};}
\foreach \v [count=\i] in \a {\decisiontile{\i}{13}{\v}}
\foreach \v [count=\i] in \b {\decisiontile{\i}{5}{\v}}
\end{scope}}
\end{tikzpicture}\par
\captionsetup{hypcap=false}\captionof{figure}{\textbf{Agreement for the changes in \cref{tab:choices}.} A teal plus favors the candidate, a crimson minus favors the incumbent, and a gray circle indicates an unresolved comparison. The fifth MuSiQue comparison gives opposing recommendations.}\label{fig:decisionmap}
\end{center}
\paragraph{Agreement and uncertainty.} On MuSiQue the two sources agree for choices 2 and 8. Five comparisons have a decisive result on one population and an unresolved result on the other. For choice 5 the estimates are on opposite sides of zero and both intervals exclude zero. On 2Wiki the only discrepancy occurs for choice 6, where the benchmark interval reaches zero. The planned criterion required agreement on at least 12 of 16 decisions with no opposing choices. The observed pattern is nine agreements, six differences involving an unresolved decision, and one opposing choice.

\subsection{Sensitivity to the source and complexity of questions}
The planned ranking criterion was a Spearman correlation of at least 0.7 on each collection. The estimate reaches this threshold on 2Wiki. Restricting MuSiQue to its 518 two-hop benchmark questions yields $0.15$ \ci{-0.25}{+0.50}, close to the full benchmark estimate of 0.14. Matching the nominal number of reasoning steps leaves substantial differences in the sampled relationships and the information available to the reader.

The 400 test questions linked to earlier open questions yield rank correlations of 0.30 on MuSiQue and 0.75 on 2Wiki. The other 200 questions from the same graph yield 0.10 and 0.74. The corresponding values for the directly extracted graph are 0.09 and 0.73. The text-only MuSiQue set yields $0.30$ \ci{-0.06}{+0.66} and four agreements across the eight decisions. Across these variations the difference between collections persists.

\clearpage\section{Prior knowledge and the relevance of predictions to user questions}\label{app:prior}\setcounter{table}{0}\setcounter{figure}{0}\setcounter{equation}{0}
\subsection{Conditional agreement and the contribution to the matched gap}
A model can pose a question whose answer is missing from the current passage even if it can supply that answer from prior knowledge. To measure how often this occurs, we sample 300 fulfilled questions separately for each corpus and each side of the comparison. The issuing model receives only the question. A judge compares its response with the value in the later fact. This estimates $\Pr(K=1\mid Y=1)$, where $Y$ denotes fulfillment and $K$ denotes agreement with the answer generated in isolation.
\par\smallskip\begingroup\centering\smalltab\renewcommand{\arraystretch}{1.11}
\captionsetup{hypcap=false}\captionof{table}{\textbf{Closed-book agreement among fulfilled questions (\%).} We draw 300 fulfilled items per cell from the reference extractor and resample items within each cell for the intervals.}\label{tab:known}
\begin{tabular*}{\linewidth}{@{\extracolsep{\fill}}lrr@{}}
\toprule
\thd{Corpus}&\thd{Issued questions}&\thd{Applicable controls} \\
\midrule
News & 74 [69, 79] & 68 [63, 74] \\
MuSiQue & 69 [64, 74] & 73 [68, 78] \\
2Wiki & 66 [61, 71] & 57 [51, 62] \\
\bottomrule
\end{tabular*}\par\endgroup\smallskip
The second analysis asks how much of the difference in fulfillment rates is associated with answers the model supplies in isolation. For a pair indexed by $i$, let $Y_i$ and $Y_i^c$ denote the fulfillment of the issued and control questions and let $K_i$ and $K_i^c$ be the corresponding agreement indicators. For $n$ matched pairs we compute
\begin{equation}\label{eq:additive}
 g_{\rm agree}=\frac{100}{n}\sum_{i=1}^{n}(Y_iK_i-Y_i^cK_i^c),\qquad
 g_{\rm other}=\frac{100}{n}\sum_{i=1}^{n}\big[Y_i(1-K_i)-Y_i^c(1-K_i^c)\big].
\end{equation}
An unfulfilled question contributes zero to both sums regardless of its unobserved agreement indicator. Adding the components in \cref{eq:additive} gives the matched gap. By contrast, subtracting the two conditional percentages in \cref{tab:known} would compare only fulfilled items and would omit the difference in the frequencies of fulfillment.
\par\smallskip\begingroup\centering\smalltab\renewcommand{\arraystretch}{1.11}
\captionsetup{hypcap=false}\captionof{table}{\textbf{Matched gap decomposition, all eligible batches.} Reference extractor with the subject-name exclusion. The two components are matched differences in fulfillment associated with agreement or disagreement with the independently generated closed-book answer.}\label{tab:priorsplit}
\begin{tabular*}{\linewidth}{@{\extracolsep{\fill}}lrrr@{}}
\toprule
\thd{Corpus}&\thd{Total gap}&\thd{Agreement}&\thd{Other} \\
\midrule
News & \est{+2.6}{+1.0}{+4.4} & \est{+2.5}{+1.0}{+4.0} & \est{+0.2}{-0.7}{+1.1} \\
2Wiki & \est{+1.7}{+0.1}{+3.3} & \est{+2.3}{+0.9}{+3.6} & \est{-0.5}{-1.6}{+0.6} \\
MuSiQue & \est{-0.4}{-1.9}{+1.1} & \est{-0.7}{-2.0}{+0.7} & \est{+0.3}{-0.6}{+1.1} \\
\bottomrule
\end{tabular*}\par\endgroup\smallskip
\paragraph{Interpretation.} On 2Wiki the contribution associated with agreement is larger than the total gap because the remaining component favors the control. Both components are differences between two rates and can therefore be negative. On MuSiQue the agreement component favors the control, while the remaining component favors the issued questions. The 300-item conditional samples and the complete matched analysis answer different questions about these patterns.

\subsection{Sensitivity to the extraction model}
\par\smallskip\begingroup\centering\smalltab\renewcommand{\arraystretch}{1.11}
\captionsetup{hypcap=false}\captionof{table}{\textbf{News extractor comparison, batches 1--8.} Each entry is an issued-minus-control gap with its entity bootstrap interval. The history policy uses the extractor named in that row. The same model builds the reference graph without earlier facts or open questions.}\label{tab:allmodels}
\begin{tabular*}{\linewidth}{@{\extracolsep{\fill}}lrrr@{}}\toprule\thd{Model}&\thd{Reference}&\thd{History, own graph}&\thd{History, reference graph}\\\midrule
Qwen3.5-9B&\est{-0.4}{-1.9}{+1.1}&\est{+2.0}{-0.6}{+4.8}&\est{-0.1}{-1.7}{+1.6}\\
DeepSeek-V4.1-Flash&\est{+2.9}{+1.3}{+4.6}&\est{+7.9}{+4.8}{+11.4}&\est{+1.7}{-0.2}{+3.7}\\
DeepSeek-V4-Pro&\est{+6.0}{+3.8}{+8.0}&\est{+4.8}{+2.2}{+7.8}&\est{+0.3}{-2.2}{+3.0}\\\bottomrule\end{tabular*}\par\endgroup\smallskip
\par\smallskip\begingroup\centering\smalltab\renewcommand{\arraystretch}{1.12}
\captionsetup{hypcap=false}\captionof{table}{\textbf{Components of the reference gap on news.} Both components use the full matched denominator within each model and the same issuance window as the preceding table. Estimates are in percentage points.}\label{tab:modelparts}
\begin{tabular*}{\linewidth}{@{\extracolsep{\fill}}lrrr@{}}\toprule
\thd{Model}&\thd{Total gap}&\thd{Agreement}&\thd{Other}\\\midrule
Qwen3.5-9B&\est{-0.4}{-1.9}{+1.1}&\est{-0.6}{-1.6}{+0.4}&\est{+0.1}{-1.0}{+1.3}\\
DeepSeek-V4.1-Flash&\est{+2.9}{+1.3}{+4.6}&\est{+2.6}{+1.2}{+4.0}&\est{+0.4}{-0.6}{+1.4}\\
DeepSeek-V4-Pro&\est{+6.0}{+3.8}{+8.0}&\est{+5.0}{+3.3}{+6.8}&\est{+0.9}{-0.1}{+2.0}\\\bottomrule\end{tabular*}\par\endgroup\smallskip

The ordering of the reference gaps in \cref{tab:allmodels} also appears in the agreement component of \cref{tab:modelparts}. Each extractor generates its own questions and facts. The comparison holds the documents and issuance window fixed, while allowing the resulting question populations to differ. The size of the reference gap alone therefore gives an incomplete account of which model can anticipate information that it cannot already supply.

\clearpage\subsection{Overlap between open questions and benchmark evidence}
A fact recorded in response to an earlier question can support a benchmark answer when both questions concern the same information. We examine this overlap in both directions. For each benchmark question we check whether the model asked for at least one supporting fact before reading the passage that supplied it. For each open question we determine whether the fact it requested appears among the benchmark's supporting facts. The two proportions have different denominators, as shown in \cref{tab:overlap}.
\par\smallskip\begingroup\centering\smalltab\renewcommand{\arraystretch}{1.12}
\captionsetup{hypcap=false}\captionof{table}{\textbf{Overlap between open questions and benchmark evidence.} The final row compares the accuracy of indexed retrieval under full history and reference extraction in percentage points.}\label{tab:overlap}
\begin{tabular*}{\linewidth}{@{\extracolsep{\fill}}lrr@{}}\toprule
\thd{Quantity}&\thd{MuSiQue}&\thd{2Wiki}\\\midrule
Benchmark questions with a supporting fact sought earlier&9.7\%&8.7\%\\
Open questions about a benchmark fact&0.3\%&1.3\%\\
Accuracy change from full history&\est{+1.1}{-0.9}{+3.1}&\est{-0.1}{-1.3}{+1.2}\\\bottomrule\end{tabular*}\par\endgroup\smallskip

A single benchmark question can depend on several facts, while many open questions can concern the same entity. The two proportions in \cref{tab:overlap} therefore need not coincide. An additional fulfilled question can also repeat a fact accessible through another passage. This overlap illustrates how evidence acquired in response to an open question could help answer a user's question. Other routes include changes in entity naming and in the distractors that enter the reader's context.

\paragraph{Chronological news.} In a separate set of 300 news questions, the reader answers 86.7\% correctly from the question alone. Changing from the reference graph to the full-history graph changes accuracy by $-2.0$ \ci{-6.7}{+2.7} points. We use news primarily to study prediction and evidence acquisition in publication order. The Wikipedia benchmarks provide larger independent tests of retrieval and integration across views.

\subsection{Choosing a retrieval system for an individual question}
System-level rankings summarize average performance. A separate exploratory experiment asks whether generated questions can train a rule that selects a retrieval procedure for each new question. The four candidates are indexed Q-PAIR, ten-passage dense retrieval, and the planned versions of Q-PAIR and dense retrieval. For each candidate $s$, we fit a ridge regression to the embeddings of the 600 questions generated from the reference graph and the binary correctness labels for that candidate. At evaluation time the rule chooses the system with the greatest predicted score,
\begin{equation}\label{eq:route}
 \widehat s(u)=\arg\max_s\widehat f_s(z_u),
\end{equation}
where $z_u$ is the question embedding and $\widehat f_s$ is the regression fitted for system $s$. To separate the allocation of questions from the relative frequency with which each system is used, we compare \cref{eq:route} with random assignment preserving the same system mix. We also report the accuracy of the best single system on the benchmark.
\par\smallskip\begingroup\centering\smalltab\renewcommand{\arraystretch}{1.12}
\captionsetup{hypcap=false}\captionof{table}{\textbf{Exploratory selection of one system per question.} Accuracy is measured on the independent benchmark questions. The best single system is a retrospective comparison.}\label{tab:route}
\begin{tabular*}{\linewidth}{@{\extracolsep{\fill}}lrr@{}}\toprule
\thd{Selection procedure}&\thd{MuSiQue (\%)}&\thd{2Wiki (\%)}\\\midrule
Regression fitted to generated questions&66.4&89.0\\
Random choice preserving selection frequencies&66.5&89.1\\
Best single candidate&70.6&90.2\\\bottomrule\end{tabular*}\par\endgroup\smallskip

The learned rule and random assignment give similar estimates in \cref{tab:route}. An additional experiment fits the same type of rule on half of the labeled MuSiQue benchmark. On the remaining half, the estimated difference from the best single candidate is $+2.4$ \ci{-0.2}{+5.2} points. The two training populations differ in how they sample entities and relations, and the labeled experiment also uses a smaller evaluation set. We therefore treat this comparison as an exploratory assessment of the source of supervision.

\paragraph{Interpreting the best answer across systems.} Two dense plans that retrieve five or eight passages per step score 70.6\% and 70.5\% on MuSiQue. Choosing a correct answer whenever either plan succeeds would yield 74.8\%. This 4.2-point increase over the better individual result requires knowing which outputs are correct. It quantifies disagreement between closely related systems and illustrates why the accuracy of an implementable selection rule should be evaluated on independent questions.

\clearpage\section{Statistical estimation and interpretation of planned comparisons}\label{app:stats}\setcounter{table}{0}\setcounter{figure}{0}\setcounter{equation}{0}
\subsection{Resampling questions that share an entity}
Each matched pair in H1 and H2 contributes the fulfillment indicator for the model's question minus the indicator for its control. Questions about the same subject can draw on exactly the same set of later facts. To preserve this dependence, we sample subjects rather than individual questions. Let $d_i$ be the difference for pair $i$ and $e_i$ its normalized subject. In each of 5,000 replicates we draw subjects with replacement from the set of distinct subjects. If $w_e^{(b)}$ is the multiplicity of subject $e$ in replicate $b$, the resampled estimate is
\begin{equation}\label{eq:bootstrap}
 g^{(b)}_{hj}=100\frac{\sum_{i\in I_{hj}}w_{e_i}^{(b)} d_i}{\sum_{i\in I_{hj}}w_{e_i}^{(b)}}.
\end{equation}
The denominator in \cref{eq:bootstrap} counts weighted rows. An entity with several eligible questions contributes all of those questions whenever it is sampled. Averaging the subject-specific rates instead would give identical weight to subjects with different numbers of questions and would estimate a different quantity.

\paragraph{Differences across extractions.} To compare two builds we draw a single vector of weights over the union of their subjects. We then apply \cref{eq:bootstrap} to each build using its own eligible rows and subtract the resulting estimates within the replicate. A subject present in both builds receives the same weight in each. A subject present in only one contributes only to its corresponding estimate. For the three-collection average, each collection contributes one third of the mean regardless of the size of its question sample.

\subsection{Paired accuracy and ranking uncertainty}
For each question we retain the vector of system outcomes. A paired resample draws question identifiers with replacement and uses the same identifiers for both systems. Correct answers shared by the two systems and errors shared by both make zero contribution to the difference. Thus an accuracy gain is the number of corrections minus the number of newly introduced errors, divided by the number of questions and multiplied by 100. The marginal accuracy of each system alone cannot determine the uncertainty of this difference.

\paragraph{Connectivity.} We retain the support connectivity label $L_i$ with the question. For example, let $\Delta_1$ and $\Delta_0$ be the merged-minus-separate differences among linked and remaining questions, respectively, and let $\pi$ be the fraction linked. The complete benchmark difference satisfies
\begin{equation}\label{eq:mix}
 \Delta_{\rm all}=\pi\Delta_1+(1-\pi)\Delta_0.
\end{equation}
For MuSiQue, $\pi=0.367$. The linked estimate of 4.6 points and the difference between subgroups of 5.6 points imply approximately $-1.0$ point on the remaining questions. Substitution into \cref{eq:mix} gives about 1.1 points overall. For 2Wiki, $\pi=0.495$ and the corresponding approximate differences are 3.6 and 1.5 points. Both groups contribute positively to the overall estimate of 2.6 points. These calculations illustrate the weighting using rounded inputs. The statistical comparisons use the paired question outcomes.

\paragraph{System rankings.} For each of 2,000 replicates we resample the generated and independent question populations separately. Within a population every system uses the same resampled items. We recompute the ten accuracies, assign average ranks to ties, and correlate the two rank vectors. For the eight decisions we use 5,000 paired question resamples. All intervals report the 2.5th and 97.5th percentiles of the corresponding distribution.

\subsection{Scope of the analysis plans}
The planned view comparisons distinguish the effect of any expansion, the effect of crossing a view boundary, the latter effect among linked questions, and the effect of expansion under a path plan. A positive interval on each benchmark was the joint criterion for the first three comparisons. The linked comparison meets this criterion. For both full-benchmark comparisons the interval is positive on 2Wiki and spans zero on MuSiQue. The planned comparison under sequential retrieval estimated an effect without prescribing a threshold. The offline index comparison yields intervals containing zero on both benchmarks. These intervals describe the range of effects supported by the observed samples. They do not establish equivalence between procedures.

The ranking and decision criteria appear with the complete results in \cref{app:decision}. We treat the comparison of different policies' predictions on a common reference graph, decomposition by answers supplied without documents, the control that fills unused fact capacity, and per-question system selection as exploratory analyses. The intervals are pointwise and describe sampling uncertainty conditional on the observed models, document orders, graph builds, and judgments.

\end{document}